\pdfoutput=1
\documentclass[10pt,twocolumn,letterpaper]{article}

\usepackage[pagenumbers]{cvpr}

\usepackage{microtype}

\usepackage{multirow}
\usepackage{colortbl}
\definecolor{oursrow}{RGB}{229,242,236}
\usepackage{placeins}
\makeatletter
\newcount\dblfb@n
\newcommand{\DblFloatBarrier}{\par\setcounter{dbltopnumber}{3}\renewcommand{\dbltopfraction}{0.9}\global\dblfb@n=\z@\dblfb@loop}
\newcommand{\dblfb@loop}{\begingroup\let\@elt\relax\xdef\dblfb@list{\@deferlist\@dbldeferlist}\endgroup\ifx\dblfb@list\@empty\let\dblfb@next\relax\else\ifnum\dblfb@n>7 \let\dblfb@next\relax\else\global\advance\dblfb@n\@ne\null\newpage\let\dblfb@next\dblfb@loop\fi\fi\dblfb@next}
\makeatother

\usepackage{tabularx}
\usepackage{pifont}
\usepackage{tikz}
\newcommand{\yes}{\ding{51}}
\newcommand{\no}{\textcolor{black!35}{\ding{55}}}

\usepackage{siunitx}
\newlength{\tabmethodw}
\newlength{\tablabelw}
\usepackage[normalem]{ulem}

\definecolor{cvprblue}{rgb}{0.21,0.49,0.74}
\usepackage[pagebackref,breaklinks,colorlinks,allcolors=cvprblue]{hyperref}

\usepackage{fontawesome5}
\definecolor{linkrowdark}{HTML}{222222}
\newcommand{\plainlink}[2]{{\hypersetup{hidelinks}\href{#1}{#2}}}
\newcommand{\hflogo}{\raisebox{-0.2em}{\includegraphics[height=1.15em]{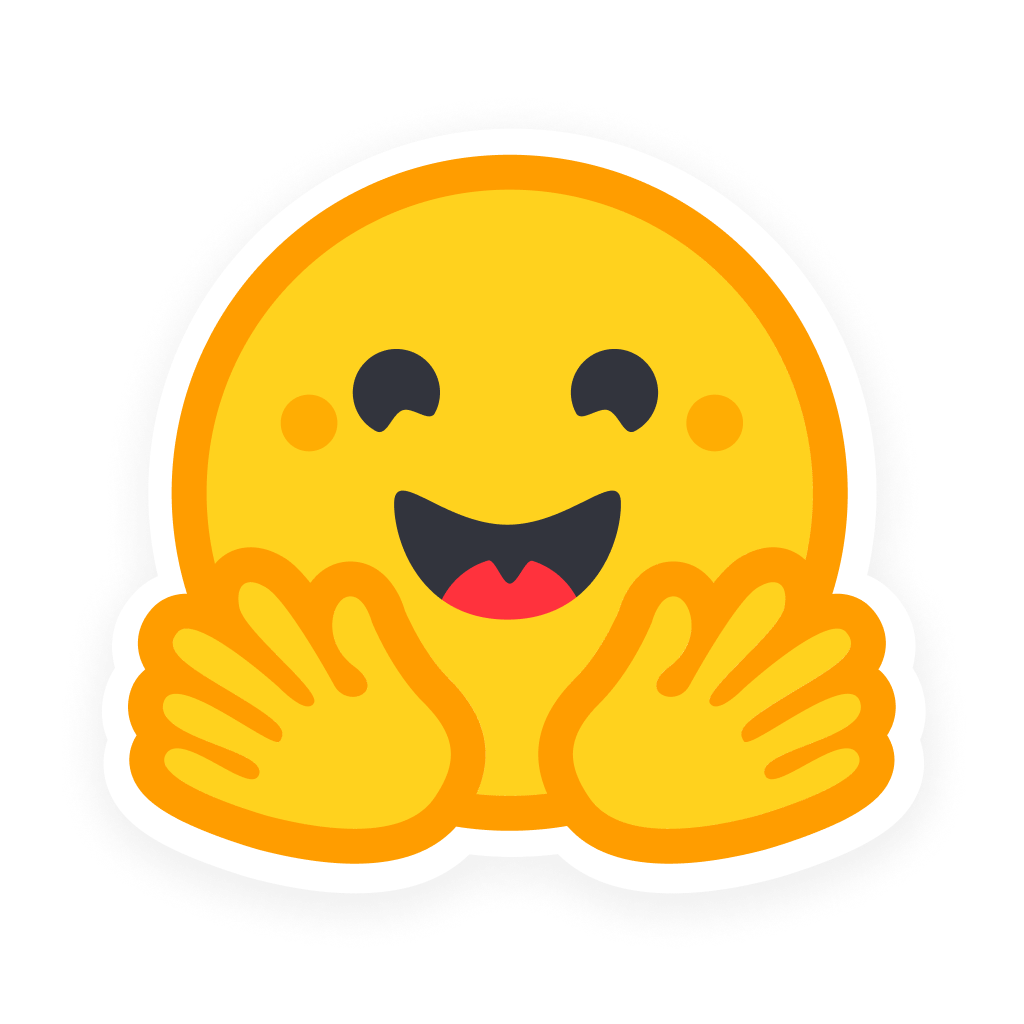}}}

\newcommand{\abovetitle}{\vspace{-0.3in}}
\newcommand{\belowtitle}{\vspace{-8pt}}
\newcommand{\titleicon}{\raisebox{-0.33\height}[0pt][0pt]{\includegraphics[height=2.75em]{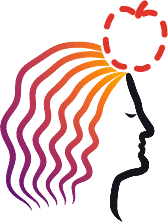}}\hspace{0.34em}}
\title{\abovetitle\titleicon GRAVITY: Physically Grounded Audio-Visual Object Removal\belowtitle}

\author{%
Zijun Cui$^{1}$\quad Weiguo Pian$^{2,3,*}$\quad Kai Wang$^{4,*}$\quad Saksham Singh Kushwaha$^{1,*}$\\
Sayan Nag$^{5}$\quad Qi Chen$^{2,3}$\quad Kuldeep Kulkarni$^{5,\dagger}$\quad Yapeng Tian$^{1,\dagger}$\\[2pt]
\small $^{1}$University of Texas at Dallas\quad $^{2}$ELLIS Institute Finland\quad $^{3}$Aalto University\quad $^{4}$University of Toronto\quad $^{5}$Adobe Research\\
\small $^{*}$Equal contribution\quad $^{\dagger}$Equal advising\\[5pt]
\small \plainlink{https://huggingface.co/datasets/ZijunCui/IsaacWave}{\hflogo\,{\color{linkrowdark}Dataset}}\quad\quad \plainlink{https://github.com/ZijunCui02/GRAVITY}{{\color{linkrowdark}\faGithub\,Code}}\quad\quad \plainlink{https://zijuncui.com/GRAVITY/}{{\color{linkrowdark}\faGlobe\,Homepage}}
}

\begin{document}
\twocolumn[{%
\renewcommand\twocolumn[1][]{#1}%
\maketitle
\begin{center}
    \centering
    \captionsetup{type=figure}\vspace{-20pt}
    \includegraphics[width=\textwidth]{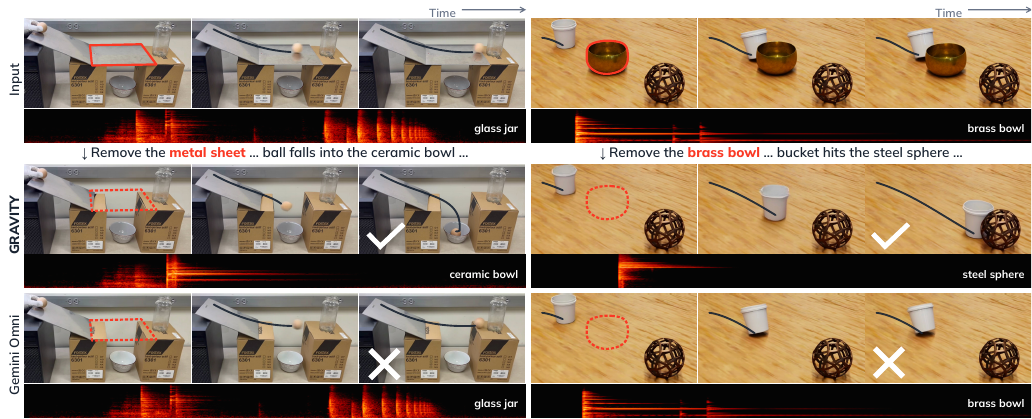}
    \vspace{-7mm}
    \captionof{figure}{\textbf{Removing an object leads to new trajectories, contacts and sounds.} GRAVITY generalizes to real-world recordings after training only on IsaacWave simulations. Both models receive the same edit description for each example. \textbf{Left:} removing the metal sheet from a real-world scene. With GRAVITY, the wooden ball falls into the bowl and makes a ceramic ring; with Gemini Omni, it rolls across the air gap and keeps its original sounds. \textbf{Right:} removing the brass bowl from an IsaacWave scene. With GRAVITY, the plastic bucket slides on, hits the steel sphere and makes a short metal click; with Gemini Omni, it hits an invisible wall and keeps the sustained brass rings.}
    \label{fig:teaser}
    \vspace{-5pt}
\end{center}
}]

\begin{abstract}
Removing an object from interactions changes the state of the world, and a different state leads to a different future: other objects could take new paths, contact new objects of different materials, and make new sounds. Recent video object removal methods begin to delete an object together with some of its effects: if a hand were deleted, the balloon it held would float up. However, these models fail when the removal leads to new contacts with different objects, and they do not generate the sounds of these new contacts. We introduce physically grounded audio-visual object removal, a new task that requires the edited audio and video to follow the causal consequences described in the removal instruction consistently with mechanics and acoustics. To observe how the same scene evolves from different world states, we simulate each scene with and without the target object in Isaac Sim and solve for the sound with modal synthesis and a GPU-accelerated wave solver. From these simulations, we build IsaacWave, the first dataset of its kind, with 49.6 hours of audio and video counterfactual pairs. We then train GRAVITY by fine-tuning a pretrained joint audio-video diffusion model (LTX-2.5) on IsaacWave and using two control branches to condition the model on a visual mask and an audio mask. On simulated scenes, given the same instructions, GRAVITY generates the new contacts and their sounds more faithfully than video removal, audio-visual editing, and cascaded methods, including those fine-tuned on IsaacWave. Trained only in simulation, GRAVITY generalizes what it learns to recordings of the real world. Removing an object is one of many ways to change the state of the world. We will release IsaacWave and we hope it will serve as a testbed for research on audio-visual world models.
\end{abstract}
\vspace{-14pt}
    
\section{Introduction}
\label{sec:intro}

\begin{table*}[t]
\centering
\footnotesize
\setlength{\tabcolsep}{3pt}
\renewcommand{\arraystretch}{1.0}
\begin{tabularx}{\textwidth}{l*{7}{>{\centering\arraybackslash}X}}
\toprule
& \multicolumn{4}{c}{\textbf{Sound}} & \multicolumn{3}{c}{\textbf{Data}} \\
\cmidrule(lr){2-5}\cmidrule(l){6-8}
& \mbox{Physics-based}\newline sound & FEM modal\newline synthesis & Acceleration\newline noise & Scene-wide\newline wave solve & World state\newline and actions & \mbox{Counterfactual}\newline AV pairs & Scalable\newline generation \\
\midrule
Visual simulation~\cite{nvidia2026phyxsim,greff2022kubric} & \no & \no & \no & \no & \yes & \no & \yes \\
Sound-20K~\cite{zhang2017generative} & \yes & \yes & \no & \no & \no & \no & \yes \\
ThreeDWorld~\cite{gan2020threedworld} & \yes & \no & \no & \no & \yes & \no & \yes \\
SoundSpaces 2.0~\cite{chen2022soundspaces} & \yes & \no & \no & \no & \no & \no & \yes \\
Audio-video generation~\cite{hacohen2026ltx,cui2026joint} & \no & \no & \no & \no & \no & \no & \yes \\
\midrule
\rowcolor{oursrow}\textbf{IsaacWave (ours)} & \yes & \yes & \yes & \yes & \yes & \yes & \yes \\
\bottomrule
\end{tabularx}
\caption{\textbf{Comparison with existing sources} of audio-visual data for physical interactions.}
\label{tab:compare}
\vspace{-12pt}
\end{table*}

Consider the videos in \cref{fig:teaser}.
On the left, in a real-world scene, a wooden ball rolls down a metal sheet and hits a glass jar.
If the metal sheet were removed, the ball would fall into a ceramic bowl, and we would hear the ring of ceramic instead of the clink of glass.
On the right, in a simulated scene, a plastic bucket slides into a brass bowl, and the bowl rings for about three seconds.
If the bowl were removed, the bucket would slide on and hit the steel sphere, and we would hear a short metal click instead of the long ring of brass.
In both cases, other objects take new paths, contact new objects of different materials, and make new sounds.
We call this task physically grounded audio-visual object removal.

Removing an object from interactions changes the state of the world, and a different state leads to a different future. In the new state, what we observe follows the laws of mechanics and acoustics: the geometry of the scene guides where other objects move and what they contact, and the sound of each contact carries the geometry and materials of the colliding objects. Generating these new observations takes more than inpainting the video or removing sounds from the audio.

Recent video object removal method~\cite{motamed2026void}
can remove an object along with some of its effects:
when the hand holding a balloon is removed, the balloon
floats up. However, these methods struggle when removal
introduces new contacts with other objects, and they
cannot generate the resulting sounds
(\cref{fig:case_headphones}). Joint audio-video models
such as Gemini Omni~\cite{kavukcuoglu2026geminiomni}
generate video and audio together. In \cref{fig:teaser},
Gemini Omni receives the same edit description as GRAVITY
and removes the metal sheet. Yet the ball rolls across
an air gap, while the original collision sound remains.
In this paper, we ask \textit{whether a model can follow a removal instruction that describes its consequences and generate audio and video consistent with mechanics and acoustics.}.

To learn this, a model needs observations of the same scene with and without the target object. Existing audio-visual datasets~\cite{gemmeke2017audio, chen2020vggsound,owens2016visually} rarely contain such observations, and recording them in the real world is hard to scale. For example, it took us four days to prepare the 52 pairs of our real-world test set for a fair evaluation, from staging each scene in counterfactual setups to aligning the two takes pixel by pixel and matching their brightness and loudness.

Physical simulation can generate such observations at scale. We simulate each scene twice with the same camera, lighting, and listener, and the two runs start from states that differ only in the presence of the target object. In Isaac Sim~\cite{nvidia2025isaacsim}, we compute the motion and contacts of all objects and render the video with path tracing. The contacts excite vibration modes that we compute from the geometry and material of each object, and a GPU-accelerated wave solver~\cite{xue2024waveblender} solves for the sound these vibrations radiate into the scene as the objects move (\cref{tab:compare}). The simulation also records where and
when the scene changes. We call the resulting dataset
\textit{IsaacWave}. Its 11,391 simulated scenes span seven scene
types featuring primitive shapes and everyday objects from NVIDIA SimReady~\cite{nvidia2026simready} and other Omniverse~\cite{nvidia2026omniverse} asset libraries, totaling 49.6 hours of audio and video.

We fine-tune the pretrained joint audio-video diffusion model LTX-2.5~\cite{hacohen2026ltx} on IsaacWave alone. We condition the model on a visual mask of where the scene changes and an audio mask of when the sound changes. Each mask enters the model through its own control branch. We train the visual branch first and the audio branch second~\cite{ben2026avcontrol}, then fine-tune both streams and their control branches jointly. We call the resulting model GRAVITY. Our contributions are:
\begin{itemize}[leftmargin=1.1em,labelsep=0.45em,itemsep=1.5pt,topsep=3pt,parsep=0pt,label={\raisebox{0.15ex}{\scriptsize$\bullet$}}]
\item \textbf{Task and benchmark.} We introduce physically grounded audio-visual object removal and build its benchmark by bridging Isaac Sim and WaveBlender. Each counterfactual pair has an exact audio-visual ground truth and exact masks of where and when the scene changes.
\item \textbf{Dataset and model.} We scale the same pipeline to build IsaacWave with 49.6 hours of counterfactual pairs. We train GRAVITY on IsaacWave alone and condition it on masks through two control branches. Other methods also improve when fine-tuned on the same dataset.
\item \textbf{Sim-to-real generalization.} GRAVITY performs best on the simulated benchmark with
both ground-truth and VLM-predicted masks. Despite
training only in simulation, it generalizes to
52 real-world counterfactual pairs in IsaacWave-Real. Human evaluators prefer GRAVITY in 93.3\% of overall comparisons against four baselines.
\end{itemize}

We will publicly release IsaacWave, its benchmark,
GRAVITY, and IsaacWave-Real to advance research on
physically grounded audio-visual generation and world models.

\begin{figure*}[t]
\centering
\includegraphics[width=\textwidth]{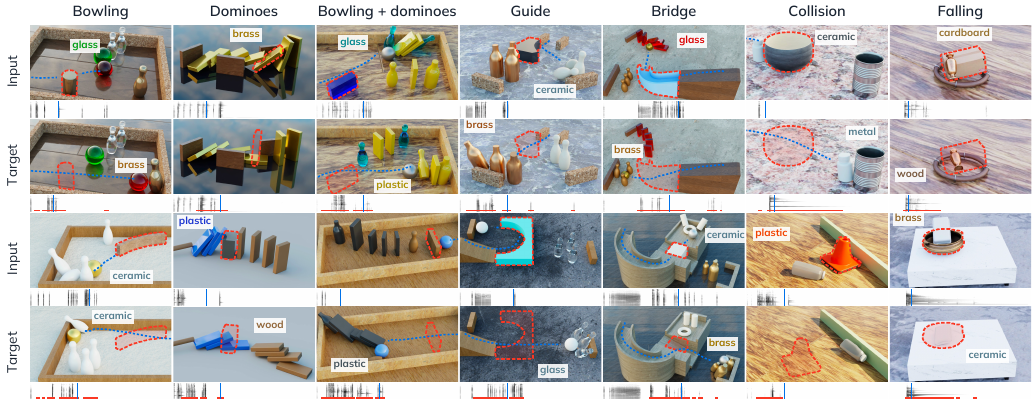}
\vspace{-5mm}
\caption{\textbf{Samples from the IsaacWave dataset.} For each scene type, we show two pairs.}
\label{fig:data}
\vspace{-5mm}
\end{figure*}

\section{Related Work}
\label{sec:related}

Video object removal has progressed from inpainting the background behind an object~\cite{zhou2023propainter,zhang2024avid,li2025diffueraser,bian2025videopainter,zi2026minimax} to erasing its shadows and reflections~\cite{lu2021omnimatte,lee2025generative,samuel2025omnimattezero,miao2026rose,kushwaha2026object,fu2026effecterase}. Most recently, VOID~\cite{motamed2026void} deletes an object together with its interactions with other objects. Image object removal has also been trained on photographs of scenes before and after an object is removed~\cite{winter2024objectdrop}. Audio-visual editing methods change the semantic content of both the video and the audio~\cite{liang2024language,Lin2025WACV,zheng2026instructav2av,fu2510object,chen2026javedit}, and recent methods remove the sound of an object~\cite{guo2026tv} or the object together with its sound~\cite{xu2025schrodinger}. In our task, removing an object also changes the contacts and sounds of the other objects, and the model generates these changes in both video and audio.

Joint audio-video models such as LTX-2.5~\cite{hacohen2026ltx}, Gemini Omni~\cite{kavukcuoglu2026geminiomni}, and MiniMax H3~\cite{minimax2026h3} generate video and audio together, and video-to-audio models such as MMAudio~\cite{cheng2025mmaudio}, HunyuanVideo-Foley~\cite{shan2025hunyuanvideo}, OmniSonic~\cite{pian2026omni}, VisioSonic~\cite{wang2026hear} generate the sound for a given video. Benchmarks find that the video and audio of these models do not always follow physics~\cite{cui2026joint,xie2025phyavbench,li2026benchmarking}. PAVAS~\cite{hyunbin2026pavas} estimates object mass and velocity from the input video and uses them to condition sound generation. ControlNet~\cite{zhang2023adding} adds control branches to a pretrained diffusion model, and AVControl~\cite{ben2026avcontrol} trains such controls for audio-video models. IC-LoRA~\cite{huang2024context} conditions a model on references placed in its context. GRAVITY adds mask control branches to LTX-2.5 and generates the video and audio of the scene without the target object.

Audio-visual datasets such as AudioSet~\cite{gemmeke2017audio}
and VGGSound~\cite{chen2020vggsound} rarely capture the same
scene with and without an object. Greatest Hits~\cite{owens2016visually},
RealImpact~\cite{clarke2023realimpact}, and
ObjectFolder~\cite{gao2023object} record physical impacts,
but real-world collection is difficult to scale.
Physical simulation offers controlled interactions and
access to world states, yet many datasets focus on visual
dynamics without sound~\cite{nvidia2026phyxsim,greff2022kubric}.
Decades of computer graphics research have modeled
contact-driven vibrations and sound radiation
~\cite{van1998sounds,van2001foleyautomatic,o2002synthesizing,zheng2011toward},
later incorporating acceleration noise~\cite{chadwick2012precomputed}
and wave-based propagation~\cite{wang2018toward}, accelerated
on GPUs by WaveBlender~\cite{xue2024waveblender}.
Existing datasets use parts of this pipeline
(\cref{tab:compare}): Sound-20K uses modal synthesis
~\cite{zhang2017generative}, ThreeDWorld generates
material-dependent impact sounds~\cite{gan2020threedworld},
and SoundSpaces 2.0 simulates room acoustics
~\cite{chen2022soundspaces}. In contrast, IsaacWave
integrates object dynamics, contact-driven sound synthesis,
and wave-based propagation to generate paired audio-visual
counterfactuals of object removal.

\begin{figure*}[t]
\centering
\includegraphics[width=\textwidth]{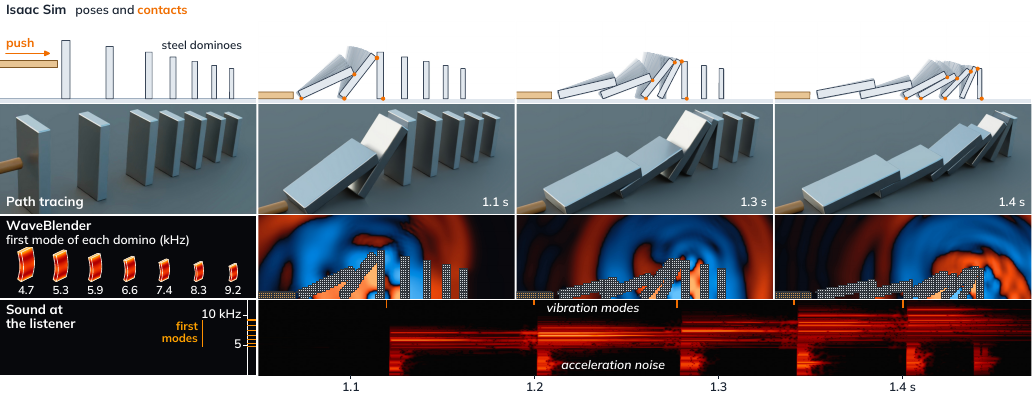}
\vspace{-7.5mm}
\caption{\textbf{Simulation pipeline.} Given a scene description, we simulate the dynamics in Isaac Sim, path-trace the video from the recorded poses, and synthesize the sound from the recorded contacts with FEM modes, acceleration noise and a wave solve.}
\label{fig:pipeline}
\vspace{-5mm}
\end{figure*}

\section{Method}
\label{sec:method}

\looseness=-1 Given the audio and video of a scene, a text prompt that describes how removing an object changes the scene, a visual mask of where the scene changes, and an audio mask of when the sound changes, GRAVITY rewrites the interactions of the remaining objects in both audio and video. We simulate each scene with and without the object (\cref{sec:data}) and fine-tune a joint audio-video diffusion model on the resulting pairs (\cref{sec:model}).

\subsection{IsaacWave Dataset}
\label{sec:data}

\looseness=-1 We build seven types of scenes from two kinds of objects (\cref{fig:data}). The primitive shapes include balls, blocks, dominoes, bottles, and bowling pins, and the 276 everyday objects, such as bowls, vases, traffic cones, and pails, come from NVIDIA SimReady~\cite{nvidia2026simready} and other Omniverse~\cite{nvidia2026omniverse} asset libraries. Five of the types are chain reactions on fixed trays, rails, guides, and bridges. In the collision and falling scene types, everyday objects slide into or fall onto each other. We create 690 scene designs across these seven types. In each design, the object to remove can be a link in a chain of collisions, a guide that redirects a ball, or a blocker that stops it. Removing a curved rail lets a ball roll straight into a different pin, removing a curved chute lets a ball drop to the floor and hit pins instead of dominoes, and removing a brass bowl lets a falling object land directly on the ceramic block below (\cref{fig:data}). From these designs, we generate 11,391 scenes by randomizing the choice of objects, their materials, sizes, and positions, the floor surface, and the camera pose. Each object has one of ten acoustic materials, such as wood, plastic, ceramic, glass, steel, and brass. The renderer uses vMaterials~\cite{nvidia2026vmaterials} finishes for primitive shapes, fixtures, and floors, and lights the scenes with HDRI environment maps~\cite{nvidia2026phyxsim}.

The simulation of a pair runs once until the removed object first affects the other objects and then branches into the input clip with the object and the target clip without it. We use a physics time step of 0.1~ms in Isaac Sim and record the poses and contact impulses of all objects at each step.
We render 3- to 5-second videos at $1280 \times 720$ pixels and 30 frames per second using path tracing~\cite{kajiya1986rendering}.
For training and evaluation, we center-crop each frame to a $12{:}7$ aspect ratio and resize it to $768 \times 448$ pixels.

The same contact impulses drive the sound (\cref{fig:pipeline}). For each object, we build a watertight tetrahedral mesh~\cite{labelle2007isosurface}, compute its vibration modes~\cite{lehoucq1998arpack}, and solve for the modal response to the contact forces,
\begin{equation}
\mathbf{K}\mathbf{u}_i = \omega_i^2\,\mathbf{M}\mathbf{u}_i,
\qquad
\ddot{q}_i + (\alpha + \beta\,\omega_i^2)\,\dot{q}_i + \omega_i^2\,q_i = \mathbf{u}_i^{\top}\mathbf{f}(t),
\label{eq:modal}
\end{equation}
where $\mathbf{M}$ and $\mathbf{K}$ are the mass and stiffness matrices of the mesh, $\omega_i$ and $\mathbf{u}_i$ are the frequency and the mass-normalized shape of mode $i$, $q_i(t)$ is the modal coordinate of mode $i$, $\alpha$ and $\beta$ are the Rayleigh damping coefficients, and $\mathbf{f}(t)$ is the contact force from Isaac Sim. The density, Young's modulus, Poisson's ratio, $\alpha$, and $\beta$ of each material come from ObjectFolder~\cite{gao2021objectfolder,gao2022objectfolder} or from handbook values~\cite{cremer1988structure,rumble2018crc}. The vibrating surfaces radiate sound into the air,
\begin{equation}
\frac{\partial^2 p}{\partial t^2} = c^2\,\nabla^2 p \quad \text{in } \Omega(t),
\qquad
\frac{\partial p}{\partial \mathbf{n}} = -\rho\,a_n \quad \text{on } \Gamma(t),
\label{eq:wave}
\end{equation}
where $p$ is the sound pressure, $c$ and $\rho$ are the speed of sound and the density of air, $\Omega(t)$ is the air around the objects at time $t$, $\Gamma(t)$ is the surface of the objects and the floor, and $a_n$ is the normal acceleration of the surface. On each object, $a_n$ combines the acceleration due to modal vibrations with the rigid-body acceleration at each contact, the source of acceleration noise. On the floor, $a_n = 0$. WaveBlender~\cite{xue2024waveblender} solves \cref{eq:wave} on a 5~mm grid at 144~kHz and models reflections and diffraction as the objects move. A listener at the camera records mono audio at 44.1~kHz. The audio and video of a clip therefore come from the same contact events.

\begin{figure*}[t]
\centering
\includegraphics[width=\textwidth]{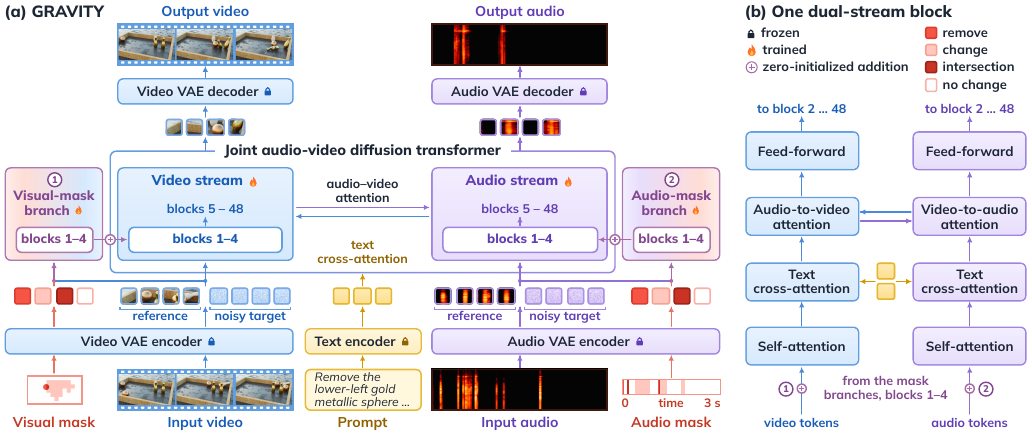}
\caption{\textbf{Architecture of GRAVITY.} The input video and audio are encoded by frozen VAEs and concatenated with the noisy target tokens of the same modality. Each mask conditions the model through a zero-initialized copy of its first four blocks.}
\label{fig:model}
\vspace{-5mm}
\end{figure*}

Each pair also has a visual mask of where the picture changes and an audio mask of when the sound changes. The visual mask is a video at the resolution of the clip, and the audio mask has one value per 10-ms audio frame. We compute both from the simulation records of the pair, following the quadmask of VOID~\cite{motamed2026void} with four labels, \emph{remove}, \emph{change}, \emph{intersection}, and \emph{no change}. In the visual quadmask, \emph{remove} marks pixels occupied by the removed object in the input clip, and \emph{change} marks pixels where the remaining scene changes. In the audio quadmask, \emph{remove} marks sounds from contacts involving the removed object, and \emph{change} marks frames where the contact sounds of the remaining objects differ between the two clips. Each audio span starts at the contact and extends through its acoustic decay. In both quadmasks, \emph{intersection} marks pixels or audio frames where both conditions apply, and \emph{no change} marks those where neither applies. At test time, the masks come either from the simulation or from a VLM agent that sees only the input. We detail both in the supplementary material. For each simulated pair, we use Gemini~\cite{comanici2025gemini} to write a removal instruction from both clips and the simulation records of object identities, materials, and contacts. We instruct Gemini to describe the resulting changes in motion and sound and to adhere strictly to the recorded contacts.

We check each pair against the intended outcome of the removal using the simulated motions and contacts. We split the 11,391 scenes into 10,131 for training, 420 for validation, and 840 for testing. Each of the seven scene types contributes 60 validation scenes and 120 test scenes. We also watch and listen to every validation and test pair. For 8,028 of the training scenes, we record from two widely separated viewpoints for both the camera and the listener. Both views stay in the training split, which has 18,159 pairs. More details on the simulation are in the supplementary material.

\subsection{GRAVITY Model}
\label{sec:model}

\looseness=-1 GRAVITY builds on LTX-2.5~\cite{hacohen2026ltx}, a joint audio-video diffusion transformer with 22B parameters and 48 blocks, pretrained with flow matching~\cite{lipman2022flow}. Each block updates separate video and audio streams, with cross-attention in both directions.

We encode the input video and audio with their respective frozen VAEs and concatenate the resulting reference tokens with the noisy target tokens in each stream (\cref{fig:model}). The pretrained text encoder encodes the removal instruction, and both streams attend to it through cross-attention. Each mask is encoded by the frozen VAE of its modality. A control branch~\cite{zhang2023adding} made of copies of the first four blocks reads the mask tokens together with the reference and target tokens of the same stream. We project each branch block's output through a zero-initialized layer and add it to the input of the corresponding block in the main model. We add LoRA~\cite{hu2021lora} of rank 32 to the attention and feed-forward layers of every block. We use separate flow-matching losses on the video and audio target tokens. The first two stages train video and audio in turn~\cite{ben2026avcontrol}, updating only the corresponding mask branch and stream LoRA weights. In the final stage, we enable LoRA on cross-attention between the streams and jointly train both mask branches and all LoRA weights on the sum of the two losses. We train each stage until convergence with AdamW~\cite{loshchilov2017decoupled} and a global batch of 64, and we drop each mask for 10\% of the training samples. More training details are in the supplementary material.

\section{Experiments}
\label{sec:exp}

\begin{table*}[t]
\centering
\footnotesize
\setlength{\tabcolsep}{3.7pt}
\renewcommand{\arraystretch}{1.12}
\settowidth{\tabmethodw}{LTX-2.5 IC-LoRA [28] + SAM Audio [62]}%
\settoheight{\tablabelw}{\scriptsize Released}%
\begin{tabular}{@{}p{\tablabelw}p{\tabmethodw} *{9}{c}}
\toprule
& & \multicolumn{4}{c}{\textbf{Video}} & \multicolumn{4}{c}{\textbf{Audio}} & {\textbf{Sync}} \\
\cmidrule(lr){3-6} \cmidrule(lr){7-10} \cmidrule(l){11-11}
& Method & {PSNR$\uparrow$} & {DreamSim$\downarrow$} & {DINOv2$\uparrow$} & {LPIPS$\downarrow$} & {LSD$\downarrow$} & {CPRS$\uparrow$} & {KL PaSST$\downarrow$} & {KL PANNs$\downarrow$} & {DeSync$\downarrow$} \\
\midrule
 & \textcolor{gray}{Unedited input} & \textcolor{gray}{23.89} & \textcolor{gray}{0.135} & \textcolor{gray}{0.867} & \textcolor{gray}{0.102} & \textcolor{gray}{0.94} & \textcolor{gray}{0.253} & \textcolor{gray}{0.67} & \textcolor{gray}{0.64} & \textcolor{gray}{0.20} \\
\midrule
 & VOID~\cite{motamed2026void} + MMAudio~\cite{cheng2025mmaudio} & 25.15 & 0.104 & 0.873 & 0.190 & 4.73 & 0.491 & 2.53 & 2.69 & 0.37 \\
 & VOID + HunyuanVideo-Foley~\cite{shan2025hunyuanvideo} & 25.15 & 0.104 & 0.873 & 0.190 & 4.55 & 0.492 & 2.58 & 2.72 & 0.45 \\
 & Object-WIPER~\cite{kushwaha2026object} + MMAudio & 21.29 & 0.215 & 0.735 & 0.289 & 5.72 & 0.482 & 3.43 & 3.43 & 0.46 \\
 & LTX-2.5 IC-LoRA~\cite{huang2024context} + SAM Audio~\cite{shi2025sam} & 21.06 & 0.201 & 0.675 & 0.288 & 1.75 & 0.484 & 2.09 & 1.75 & 0.86 \\
 & AVED~\cite{Lin2025WACV} & 21.05 & 0.205 & 0.754 & 0.260 & \uuline{1.65} & 0.415 & \uuline{0.90} & \uuline{0.90} & 0.54 \\
 & InstructAV2AV~\cite{zheng2026instructav2av} & 21.38 & 0.232 & 0.723 & 0.257 & 2.42 & 0.469 & 1.57 & 1.55 & 0.55 \\
 & MiniMax H3~\cite{minimax2026h3} & 16.58 & 0.156 & 0.840 & 0.320 & 2.03 & 0.401 & 0.99 & 1.09 & 0.30 \\
\multirow{-8}{*}{\rotatebox[origin=c]{90}{\scriptsize Released}} & Gemini Omni Flash~\cite{kavukcuoglu2026geminiomni} & 21.09 & 0.111 & 0.876 & 0.190 & 2.25 & 0.410 & \uuline{0.90} & 1.27 & 0.52 \\
\midrule
 & VOID + MMAudio & \uuline{26.42} & 0.080 & 0.892 & 0.176 & 4.71 & 0.497 & 2.51 & 2.73 & 0.29 \\
 & VOID + HunyuanVideo-Foley & \uuline{26.42} & 0.080 & 0.892 & 0.176 & 5.33 & 0.481 & 2.65 & 3.02 & 0.26 \\
 & InstructAV2AV & 25.88 & \uuline{0.072} & \uuline{0.906} & \uuline{0.114} & 2.08 & \uuline{0.569} & 0.98 & 1.22 & \uuline{0.23} \\
\rowcolor{oursrow}\cellcolor{white}\multirow{-4}{*}{\rotatebox[origin=c]{90}{\scriptsize Trained}} & \textbf{GRAVITY (ours)} & \textbf{28.00} & \textbf{0.040} & \textbf{0.937} & \textbf{0.089} & \textbf{0.74} & \textbf{0.716} & \textbf{0.34} & \textbf{0.38} & \textbf{0.15} \\
\bottomrule
\end{tabular}
\vspace{-3mm}
\caption{\textbf{Comparison on the IsaacWave test set} with simulated masks. KL is computed on the audio tags of PaSST and PANNs, and CPRS follows PhyAVBench with CLAP embeddings. The unedited input is shown for reference.}
\label{tab:main}
\vspace{-3mm}
\end{table*}

\begin{table*}[t]
\centering
\footnotesize
\setlength{\tabcolsep}{3.7pt}
\renewcommand{\arraystretch}{1.12}
\settowidth{\tabmethodw}{LTX-2.5 IC-LoRA [28] + SAM Audio [62]}%
\settoheight{\tablabelw}{\scriptsize Released}%
\begin{tabular}{@{}p{\tablabelw}p{\tabmethodw} *{9}{c}}
\toprule
& & \multicolumn{4}{c}{\textbf{Video}} & \multicolumn{4}{c}{\textbf{Audio}} & {\textbf{Sync}} \\
\cmidrule(lr){3-6} \cmidrule(lr){7-10} \cmidrule(l){11-11}
& Method & {PSNR$\uparrow$} & {DreamSim$\downarrow$} & {DINOv2$\uparrow$} & {LPIPS$\downarrow$} & {LSD$\downarrow$} & {CPRS$\uparrow$} & {KL PaSST$\downarrow$} & {KL PANNs$\downarrow$} & {DeSync$\downarrow$} \\
\midrule
 & \textcolor{gray}{Unedited input} & \textcolor{gray}{23.89} & \textcolor{gray}{0.135} & \textcolor{gray}{0.867} & \textcolor{gray}{0.102} & \textcolor{gray}{0.94} & \textcolor{gray}{0.253} & \textcolor{gray}{0.67} & \textcolor{gray}{0.64} & \textcolor{gray}{0.20} \\
\midrule
 & VOID~\cite{motamed2026void} + MMAudio~\cite{cheng2025mmaudio} & 25.02 & 0.104 & 0.874 & 0.193 & 4.73 & 0.490 & 2.55 & 2.77 & 0.38 \\
 & VOID + HunyuanVideo-Foley~\cite{shan2025hunyuanvideo} & 25.02 & 0.104 & 0.874 & 0.193 & 4.40 & 0.490 & 2.67 & 2.73 & 0.46 \\
 & Object-WIPER~\cite{kushwaha2026object} + MMAudio & 21.30 & 0.215 & 0.730 & 0.289 & 5.71 & 0.489 & 3.44 & 3.39 & 0.44 \\
\multirow{-4}{*}{\rotatebox[origin=c]{90}{\scriptsize Released}} & LTX-2.5 IC-LoRA~\cite{huang2024context} + SAM Audio~\cite{shi2025sam} & 21.14 & 0.203 & 0.668 & 0.290 & \uuline{1.75} & 0.484 & \uuline{2.15} & \uuline{1.77} & 0.88 \\
\midrule
 & VOID + MMAudio & \uuline{26.08} & \uuline{0.084} & \uuline{0.888} & \uuline{0.180} & 4.69 & 0.494 & 2.54 & 2.68 & \uuline{0.28} \\
 & VOID + HunyuanVideo-Foley & \uuline{26.08} & \uuline{0.084} & \uuline{0.888} & \uuline{0.180} & 4.28 & \uuline{0.497} & 2.72 & 2.73 & 0.38 \\
\rowcolor{oursrow}\cellcolor{white}\multirow{-3}{*}{\rotatebox[origin=c]{90}{\scriptsize Trained}} & \textbf{GRAVITY (ours)} & \textbf{27.16} & \textbf{0.050} & \textbf{0.928} & \textbf{0.099} & \textbf{0.92} & \textbf{0.680} & \textbf{0.40} & \textbf{0.42} & \textbf{0.14} \\
\bottomrule
\end{tabular}
\vspace{-3mm}
\caption{\textbf{Comparison on the IsaacWave test set} with agentic masks. Methods that take no masks are in \cref{tab:main}.}
\label{tab:agentic}
\vspace{-3mm}
\end{table*}

\looseness=-1 We evaluate on the IsaacWave test set, using the simulated targets as references. For a fair comparison, all methods receive the same description of the intended changes, with wording adapted to their prompting guidelines. For methods that accept masks, we consider two settings. In the simulated-mask setting, quadmasks are derived from paired simulations. In the agentic-mask setting, a VLM agent~\cite{anthropic2025claudecode} predicts quadmasks using only the input audio and video, the removal instruction, and a click on the target object. Within each setting, all mask-based methods receive identical quadmasks. More details on the settings of all methods are in the supplementary material. Results for the simulated- and agentic-mask settings are
reported in \cref{tab:main,tab:agentic}, respectively.

\begin{table*}[t]
\centering
\footnotesize
\setlength{\tabcolsep}{3.7pt}
\renewcommand{\arraystretch}{1.12}
\settowidth{\tabmethodw}{LTX-2.5 IC-LoRA [28] + SAM Audio [62]}%
\settoheight{\tablabelw}{\scriptsize Released}%
\begin{tabular}{@{}p{\tablabelw}p{\tabmethodw} *{9}{c}}
\toprule
& & \multicolumn{4}{c}{\textbf{Video}} & \multicolumn{4}{c}{\textbf{Audio}} & {\textbf{Sync}} \\
\cmidrule(lr){3-6} \cmidrule(lr){7-10} \cmidrule(l){11-11}
& Method & {PSNR$\uparrow$} & {DreamSim$\downarrow$} & {DINOv2$\uparrow$} & {LPIPS$\downarrow$} & {LSD$\downarrow$} & {CPRS$\uparrow$} & {KL PaSST$\downarrow$} & {KL PANNs$\downarrow$} & {DeSync$\downarrow$} \\
\midrule
 & Baseline & 26.74 & 0.055 & 0.924 & 0.104 & 0.96 & 0.672 & 0.45 & 0.47 & \textbf{0.15} \\
 & Stage 1 & 27.68 & 0.045 & 0.930 & 0.093 & 3.46 & 0.470 & 2.19 & 2.12 & 0.48 \\
 & Stage 2 & \uuline{27.73} & \uuline{0.044} & \uuline{0.933} & \uuline{0.092} & \uuline{0.82} & \uuline{0.693} & \uuline{0.41} & \uuline{0.45} & \uuline{0.18} \\
\rowcolor{oursrow}\cellcolor{white} & \textbf{Stage 3 (GRAVITY)} & \textbf{28.00} & \textbf{0.040} & \textbf{0.937} & \textbf{0.089} & \textbf{0.74} & \textbf{0.716} & \textbf{0.34} & \textbf{0.38} & \textbf{0.15} \\
\bottomrule
\end{tabular}
\vspace{-3mm}
\caption{\textbf{Performance across training stages} on the IsaacWave test set with simulated masks.}
\label{tab:ablation}
\vspace{-5mm}
\end{table*}

\noindent
\textbf{Metrics.}
Following VOID~\cite{motamed2026void}, we report PSNR~\cite{hore2010image}, DreamSim~\cite{fu2023dreamsim}, the cosine similarity of DINOv2~\cite{oquab2023dinov2} features, and LPIPS~\cite{zhang2018unreasonable} for video, averaged over frames. Following prior work on audio-visual removal~\cite{xu2025schrodinger}, we first evaluate the edited audio with log-spectral distance (LSD) and KL divergence. We compute KL divergence between the clip-level audio-tag distributions of the output and target audio using PaSST~\cite{koutini2021efficient} and PANNs~\cite{kong2020panns}, as in prior video-to-audio evaluation~\cite{hyunbin2026pavas}.
\looseness=-1 LSD compares the log spectra of the output and the target frame by frame and is a reliable reference-based measure whenever an exact target exists, as in IsaacWave. Since a removal leaves most of the audio unchanged, LSD also rewards preserving it, and the unedited input already scores well (\cref{tab:main}). To measure the change itself, we adopt the Contrastive Physical Response Score (CPRS) of PhyAVBench~\cite{xie2025phyavbench}, which was shown to correlate strongly with expert judgments. With the CLAP audio encoder $\Phi$~\cite{wu2023large}, the ground-truth and generated changes are $\Delta^{\star}=\Phi(a_{\mathrm{tgt}})-\Phi(a_{\mathrm{in}})$ and $\Delta=\Phi(a_{\mathrm{out}})-\Phi(a_{\mathrm{in}})$, and $\mathrm{CPRS}=(1+\cos(\Delta,\Delta^{\star}))/4+e^{-5(p-1)^{2}}/2$, with $p=\Delta\cdot\Delta^{\star}/\|\Delta^{\star}\|^{2}$, rewards a change in the right direction and of the right size. The unedited input makes no change and receives the lowest CPRS, 0.253. For audio-visual synchronization, we report DeSync~\cite{cheng2025mmaudio}, the offset in seconds between the audio and the video predicted by Synchformer~\cite{iashin2024synchformer}.

\subsection{Comparison with Baselines}
\label{sec:comparison}
A natural baseline for this task is an audio-visual editing model fine-tuned on IsaacWave. We use InstructAV2AV~\cite{zheng2026instructav2av}, which edits audio and video from an instruction, and report both the released model and our fine-tuned version. We also test AVED~\cite{Lin2025WACV}, a zero-shot audio-visual editing method. General audio-video generators can also edit a clip from a reference and an instruction. We test two of them, the commercial Gemini Omni Flash~\cite{kavukcuoglu2026geminiomni} and the open-source MiniMax H3~\cite{minimax2026h3}. Video removal methods such as VOID~\cite{motamed2026void} delete an object together with its interactions but output silent video, so we build cascades that pair them with video-to-audio models. We pair VOID with MMAudio~\cite{cheng2025mmaudio} and HunyuanVideo-Foley~\cite{shan2025hunyuanvideo}, and Object-WIPER~\cite{kushwaha2026object} with MMAudio. We also fine-tune VOID on IsaacWave, with our visual masks as input. In our last cascade method, the in-context LoRA~\cite{huang2024context} of LTX-2.5~\cite{hacohen2026ltx} edits the input video, and SAM Audio~\cite{shi2025sam} removes the sound of the target object from the input audio. We fine-tune InstructAV2AV and VOID on the same IsaacWave training split as GRAVITY. Each model uses its released training code and hyperparameters and is trained until convergence.

Fine-tuning on IsaacWave helps both InstructAV2AV and VOID (\cref{tab:main}). The LSD of InstructAV2AV drops from 2.42 to 2.08 and its CPRS rises from 0.469 to 0.569. The PSNR rises from 25.15 to 26.42 for VOID and from 21.38 to 25.88 for InstructAV2AV. GRAVITY leads in every column, with an LSD of 0.74, a CPRS of 0.716, and a PSNR of 28.00. The cascades with video-to-audio models generate a new soundtrack from the edited video and have LSDs between 4.55 and 5.72, whereas the cascade with SAM Audio edits the input audio and has an LSD of 1.75. With agentic masks, GRAVITY reaches an LSD of 0.92 and a CPRS of 0.680 and still leads in every column of \cref{tab:agentic}. Even with these predicted masks, it exceeds the fine-tuned InstructAV2AV in every column of \cref{tab:main}.

\subsection{Training Stages}
\label{sec:stages}
\cref{tab:ablation} follows GRAVITY through its training stages. The baseline fine-tunes LTX-2.5 on IsaacWave with the same LoRA layers and conditions it on the input audio and video and the instruction, but without the mask branches. Stage 1 trains the video stream with its mask branch and raises the PSNR from 26.74 to 27.68, while the audio stream, which this stage leaves untrained, falls behind with an LSD of 3.46. Stage 2 trains the audio stream with its mask branch and lowers the LSD to 0.82, below the 0.96 of the baseline. Joint training in Stage 3
improves all metrics over Stage 2.

\begin{figure}[t]
\centering
\includegraphics[width=\linewidth]{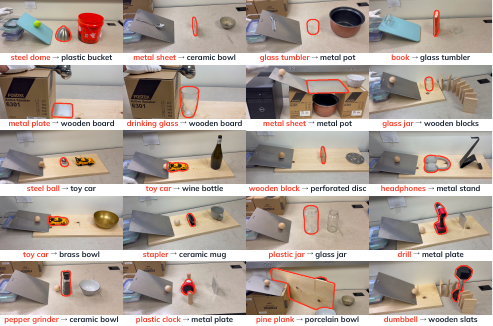}
\vspace{-7mm}
\caption{\textbf{Samples from IsaacWave-Real.} For 20 of the 52 pairs, we show a frame of the first take and outline the removed object in red. Below each frame, the arrow points from the removed object to the object that is hit instead.}
\label{fig:real_samples}
\vspace{-5mm}
\end{figure}

\begin{figure*}[t]
\centering
\includegraphics[width=0.95\textwidth]{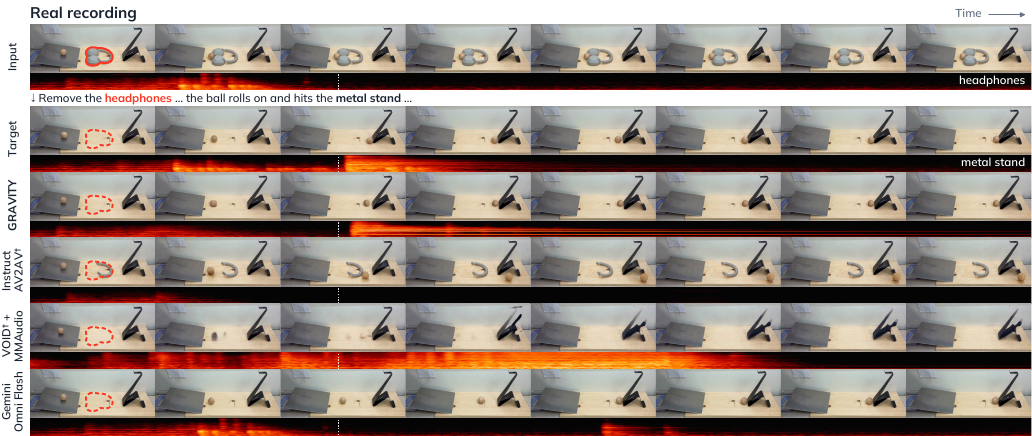}\vspace{2.5mm}
\vspace{-5mm}
\caption{\textbf{Removing the headphones from a real recording.} Without the headphones, the ball rolls on and hits the metal stand. The white dashed line marks this contact in the target recording. GRAVITY generates this contact and its metal ring close to the line. With Gemini Omni Flash, the ball still hits an invisible wall where the headphones were and keeps the original impact sound. It then rolls slowly up to the stand and touches it with only a faint knock instead of a metal ring. InstructAV2AV$^\dagger$ keeps the headphones and produces almost no sound, and VOID$^\dagger$ + MMAudio erases the ball and generates noise throughout. $^\dagger$Fine-tuned on IsaacWave.}
\label{fig:case_headphones}\vspace{2.5mm}
\vspace{-5mm}
\end{figure*}

\subsection{Real IsaacWave Dataset and Results}
Beyond the simulated test set, we record IsaacWave-Real, 52 pairs of real-world recordings (\cref{fig:real_samples}), to further evaluate generalization from simulation to the real world. 

\noindent
\textbf{IsaacWave-Real Dataset.}
We stage each scene on a counter and film it twice with a phone on a tripod, first with the object and then after the object has been taken away by hand. On the ramp, the moving object rests against two screws until it is released, and for drops, tongs extended to a marked length hold it, so it starts from the same height in both takes. The moving objects include wooden and steel balls, tennis balls, glass jars, and sliding spoons and wrenches. The collisions also involve many objects that the simulation does not contain, including books, toy cars, perforated metal discs, wine bottles, and metal headphone stands. In 44 of the 52 pairs, the object struck after the removal is made of a different material from the removed one. We cut the video and audio of both takes to the same 3 to 5 seconds and align them so that the moving object starts moving at the same moment in both takes. We then match the colors of the two takes frame by frame and paint out pixel changes that the removal does not cause, such as a human body that appears in only one take. We resize the frames to $768 \times 448$ pixels at 30 frames per second and convert the audio to mono at 44.1~kHz, both as in IsaacWave, and we also normalize the audio to the same peak level. We write the prompt of each pair by hand, and methods that accept masks use predictions from the same VLM agent as in the agentic-mask setting.

Even so, the two takes are never identical, because the ramp shifts slightly between takes, the release angle varies, and the moving objects are not perfectly symmetric. In the frames that the removal does not change, including those before it has any effect, the two recordings differ by an LSD of 0.92, whereas the two simulations of an IsaacWave pair differ by 0.07. We use the second take as the target recording, but it serves only as a pseudo reference, and we report the metrics computed against it in the supplementary material.

\vspace{1mm}
\noindent\textbf{Human evaluation.}
Humans can effortlessly tell whether the remaining objects move and sound plausibly once an object is taken away~\cite{battaglia2013simulation,kubricht2017intuitive,warren1984auditory,bordes2025intphys}, so they can compare two results without relying on the pseudo reference. We sampled 15 pairs from IsaacWave-Real and compared GRAVITY with four baselines on each pair. Eight participants completed the same 60 blinded A/B comparisons and passed three attention checks using real before-and-after pairs. With the original clip as context, they judged object removal and its consequences in video and audio. Participants preferred GRAVITY in 93.8\% of comparisons for the audio consequences and in 93.3\% overall (95\% CI 86.0--98.3\%, bootstrapped over participants and pairs; \cref{tab:human}). Each of the eight participants preferred it overall in at least 49 of the 60 comparisons. We report per-entry intervals and per-participant results in the supplementary material.

\begin{table}[t]
\centering
\footnotesize
\setlength{\tabcolsep}{2.1pt}
\begin{tabular}{@{}l *{5}{S[table-format=3.1]}@{}}
\toprule
& \multicolumn{2}{c}{\textbf{Video}} & \multicolumn{2}{c}{\textbf{Audio}} & {\textbf{Audio-Visual}} \\
\cmidrule(lr){2-3} \cmidrule(lr){4-5} \cmidrule(l){6-6}
GRAVITY vs. & {Rem.} & {Cons.} & {Rem.} & {Cons.} & {Overall} \\
\midrule
\multicolumn{6}{@{}l}{\textit{Human study}} \\
Gemini Omni Flash~\cite{kavukcuoglu2026geminiomni} & 89.2 & 90.8 & 95.0 & 94.2 & 95.8 \\
MiniMax H3~\cite{minimax2026h3} & 80.0 & 79.2 & 89.2 & 89.2 & 87.5 \\
InstructAV2AV$^\dagger$~\cite{zheng2026instructav2av} & 87.5 & 87.5 & 93.3 & 92.5 & 90.8 \\
VOID$^\dagger$~\cite{motamed2026void} + MMAudio~\cite{cheng2025mmaudio} & 97.5 & 97.5 & 99.2 & 99.2 & 99.2 \\
\textbf{All methods} & \bfseries 88.5 & \bfseries 88.8 & \bfseries 94.2 & \bfseries 93.8 & \bfseries 93.3 \\
\midrule
\multicolumn{6}{@{}l}{\textit{Agent judge}} \\
Gemini Omni Flash & 66.3 & 87.5 & 100.0 & 94.2 & 89.4 \\
MiniMax H3 & 73.1 & 90.4 & 100.0 & 96.2 & 95.2 \\
InstructAV2AV$^\dagger$ & 97.1 & 94.2 & 83.7 & 95.2 & 98.1 \\
VOID$^\dagger$ + MMAudio & 84.6 & 98.1 & 89.4 & 95.2 & 99.0 \\
\textbf{All methods} & \bfseries 80.3 & \bfseries 92.5 & \bfseries 93.3 & \bfseries 95.2 & \bfseries 95.4 \\
\bottomrule
\end{tabular}
\vspace{-3mm}
\vspace{2mm}\caption{\textbf{Preference for GRAVITY on real-world recordings}, in percent of answers, from people on 15 pairs and from a VLM agent on all 52 pairs. Rem.\ and Cons.\ ask which result better removes the object and better shows the consequences of its removal. $^\dagger$Fine-tuned on IsaacWave.}
\label{tab:human}\vspace{2mm}
\vspace{-7mm}
\end{table}

\vspace{1mm}
\noindent\textbf{Agent evaluation.}
We repeated the comparisons on all 52 pairs with a VLM agent~\cite{anthropic2025claudecode} as the judge, which saw each comparison twice with the order of the two outputs swapped. The agent received the input, the outputs of GRAVITY and a baseline, and the target recording as a pseudo reference, together with sheets of frames in which each row shows the four clips at one moment. Below each frame is the spectrogram of its clip, on which a box marks that moment. Without a reference, VLMs still struggle to tell whether objects move plausibly~\cite{bordes2025intphys}, so the pseudo reference shows the agent what could happen after the removal. On all 52 pairs, the agent prefers GRAVITY in 95.2\% of comparisons for the audio consequences and in 95.4\% overall (\cref{tab:human}).

\vspace{1mm}
\noindent\textbf{Qualitative results.}
\cref{fig:case_headphones} shows a real-world recording in which removing the headphones lets the ball roll on and hit the metal stand. GRAVITY produces this new contact and its metal ring at about the same time as in the target recording. With Gemini Omni Flash, the ball still hits an invisible wall where the headphones were and keeps the original impact sound. More case studies and videos with sound are in the supplementary material.

\DblFloatBarrier
\section{Conclusion and Discussion}
\label{sec:conclusion}

We introduced physically grounded audio-visual object removal, a new task that requires models to remove an object and generate the audio and video that follow the future state of the world without the object. We built IsaacWave, the first dataset of its kind, with 49.6 hours of physically simulated audio and video counterfactual pairs from 11,391 scenes. With IsaacWave, we turned a pretrained audio-video model into GRAVITY, our removal model, entirely in simulation, and it generalizes to real-world recordings.

\vspace{1mm}
\noindent
\textbf{Toward unified physical reasoning and generation.} GRAVITY currently relies on instructions that explicitly describe the physical consequences of object removal, rather than independently predicting them. A natural next step is to develop audio-visual world models that jointly reason about physical interactions and generate their observable consequences. Such models could infer how interventions reshape object dynamics, anticipate new contacts and sounds, and synthesize physically consistent futures directly from the initial scene and an intended action. Beyond object removal, this capability could enable models to explore alternative physical outcomes, reason about cause and effect, and predict how the world would look and sound under different interventions. By providing paired counterfactual observations grounded in physical simulation, IsaacWave offers a starting point toward this broader vision of generative world models that understand not only what happens, but why and what could happen instead.

\FloatBarrier

\section*{Acknowledgments}
This material is based upon work supported by the National Science Foundation under Award No.~2530788. We thank Adobe for a research gift and High Performance Computing at The University of Texas at Dallas (HPC@UTD) for providing computing resources and support. We acknowledge CSC~-- IT Center for Science, Finland, for access to the EuroHPC LUMI supercomputer, and the Aalto Science-IT project for computational resources on the Triton cluster. Any opinions, findings, and conclusions expressed in this material are those of the authors and do not necessarily reflect the views of the funding agencies.

{
    \small
    \bibliographystyle{ieeenat_fullname}
    \bibliography{main,suppl}
}

\clearpage
\renewcommand{\abovetitle}{}
\renewcommand{\belowtitle}{}
\clearpage
\renewcommand{\dbltopfraction}{0.99}
\renewcommand{\thefigure}{S\arabic{figure}}
\renewcommand{\thetable}{S\arabic{table}}
\renewcommand{\theequation}{S\arabic{equation}}
\setcounter{figure}{0}
\setcounter{table}{0}
\setcounter{equation}{0}
\twocolumn[{%
\renewcommand\twocolumn[1][]{#1}%
{\maketitlesupplementary\par}%
\vspace{2pt}
{\color{black!30}\rule{\textwidth}{0.4pt}}\par\vspace{8pt}
\begin{minipage}[c]{2.75in}\includegraphics[width=\linewidth]{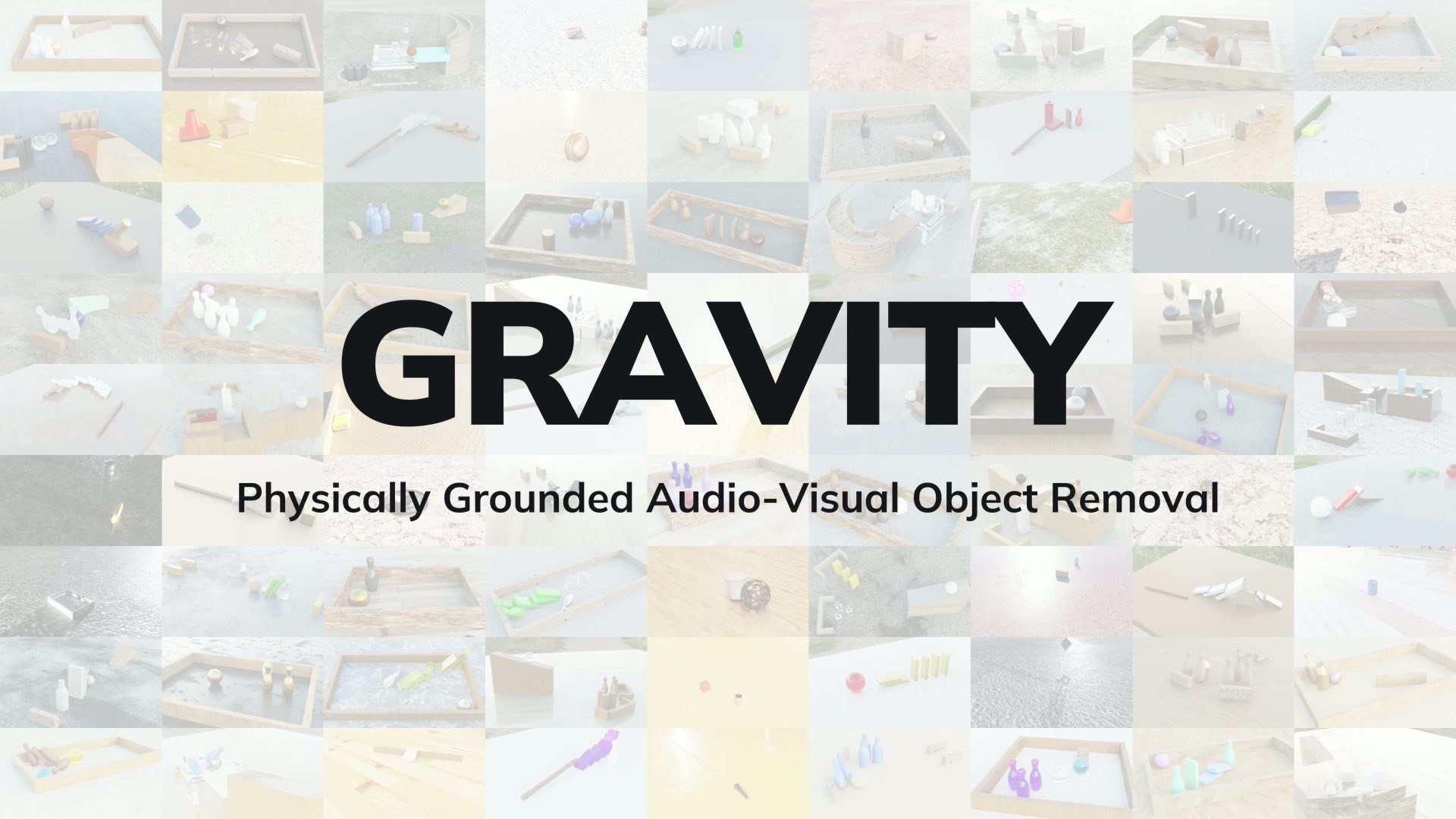}\end{minipage}\hfill
\begin{minipage}[c]{\dimexpr\textwidth-2.95in\relax}
We recommend watching the \textbf{tl;dr video} (\href{https://zijuncui.com/GRAVITY}{\mbox{zijuncui.com/GRAVITY}}) with headphones. It is a narrated overview of the task, IsaacWave, and \mbox{GRAVITY}, with results on simulated scenes and real recordings.\par\medskip
The \textbf{webpage} (\href{https://zijuncui.com/GRAVITY/results}{\mbox{zijuncui.com/GRAVITY/results}}) shows seven simulated pairs and seven real recordings, each with the input, the target, and the results of all twelve methods in our tables, with their sound.
\end{minipage}\par\vspace{8pt}
{\color{black!30}\rule{\textwidth}{0.4pt}}\par\vspace{10pt}
}]

\appendix
\crefname{appendix}{Sec.}{Secs.}
\Crefname{appendix}{Section}{Sections}
\newcommand{\promptitem}[1]{\par\hangindent=1.1em\hangafter=1\noindent\hbox to 1.1em{#1\hfil}}
\newsavebox{\promptbox}

\noindent In this supplementary material, we provide:
\begin{enumerate}[leftmargin=1.5em,itemsep=1pt,topsep=3pt,parsep=0pt,partopsep=0pt]
\item The tl;dr video, see \href{https://zijuncui.com/GRAVITY}{\mbox{zijuncui.com/GRAVITY}}.
\item The webpage with the results of all twelve methods, see \href{https://zijuncui.com/GRAVITY/results}{\mbox{zijuncui.com/GRAVITY/results}}.
\item Simulation details, see \cref{sec:suppl_sim}.
\item Quadmasks from the simulation and from the VLM agent, see \cref{sec:suppl_masks}.
\item Training details, see \cref{sec:suppl_train}.
\item Settings of all methods, see \cref{sec:suppl_settings}.
\item Real-world recordings with a pseudo reference, see \cref{sec:suppl_real}.
\item Human study, see \cref{sec:suppl_human}.
\item More case studies, see \cref{sec:suppl_case}.
\end{enumerate}

\section{Simulation Details}
\label{sec:suppl_sim}

\subsection{Scene Types}
\label{sec:suppl_sim_types}

\begin{figure*}[t]
\centering
\includegraphics[width=\textwidth]{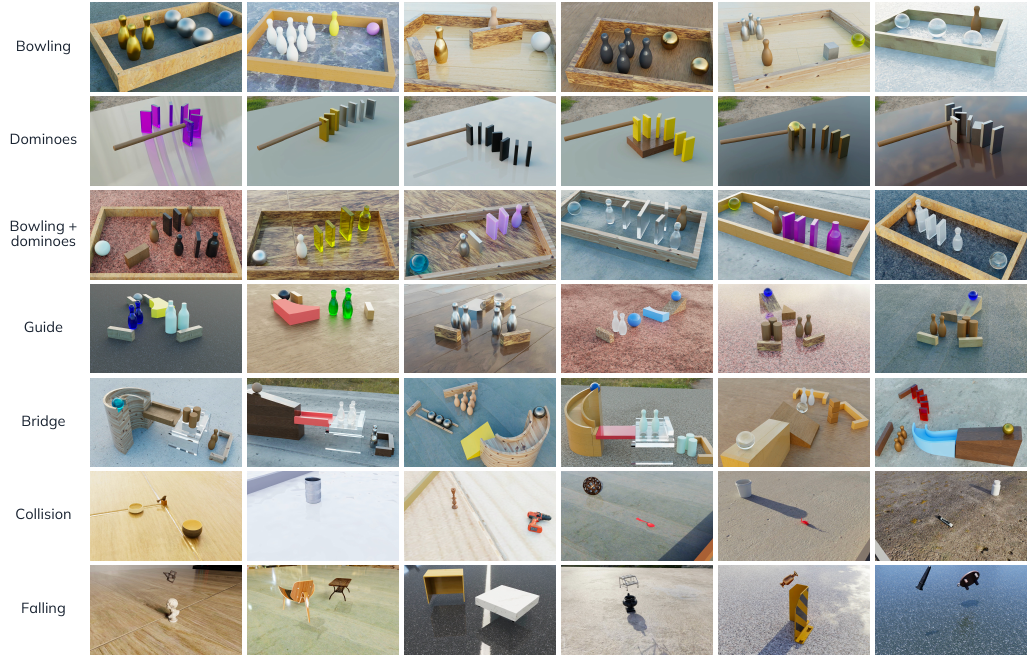}
\vspace{-6mm}
\caption{\textbf{Scenes of the seven scene types} in IsaacWave. Each row shows a frame of the input clip of six scenes of one type.}
\label{fig:suppl_scenes}
\end{figure*}

\cref{fig:suppl_scenes} shows six scenes of each of the seven scene types in Fig.~2 of the main paper. In Bowling, a ball rolls on a tray into bowling pins, bottles, cans, and other balls. Bowling + dominoes adds rows of dominoes to the tray. In Dominoes, a rod pushes the first domino of a chain on a table, and the chain turns, splits, and passes other objects. In Guide, a ball rolls into a guide, a rail, a beveled block, or a deflector that switches it between two routes, each leading to a group of pins, bottles, or cans. In Bridge, a ball rolls down a short slope onto a track, and a piece of the track, such as a bridge, decides which level or route the ball takes. In Collision, a pushed everyday object slides across the floor into other everyday objects. In Falling, everyday objects fall onto the floor or onto each other.

\subsection{Designs and Scenes}
\label{sec:suppl_sim_designs}

\begin{figure}[t]
\centering
\includegraphics[width=\columnwidth]{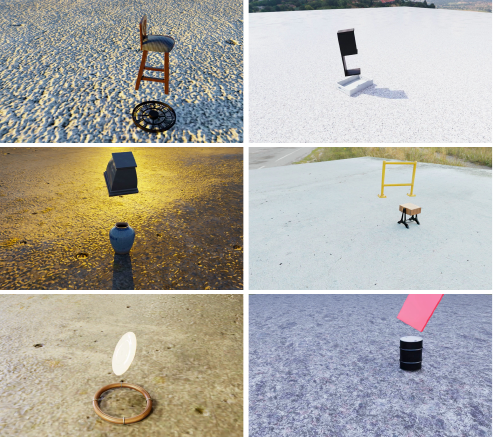}
\caption{\textbf{Six scenes of one Falling design}, in which the object to remove lands on the floor first and the mover falls onto it. The scenes differ in the objects, their positions, the floor surface, and the camera pose.}
\label{fig:suppl_design}
\end{figure}

A design fixes the apparatus of a scene, the role of each object, and the contacts that each clip must contain. The roles are the mover that starts the interaction, the object to remove, and the objects that the mover or the objects it sets in motion reach in each clip. In one Falling design, the object to remove lands on the floor first, the mover then falls onto it, and without that object the mover must reach the floor. A scene draws from its design the choice of objects, their materials, sizes, and positions, the floor surface, and the camera pose. \cref{fig:suppl_design} shows six scenes of this design.

\subsection{Objects and Vibration Modes}
\label{sec:suppl_sim_objects}

\begin{figure}[t]
\centering
\includegraphics[width=\columnwidth]{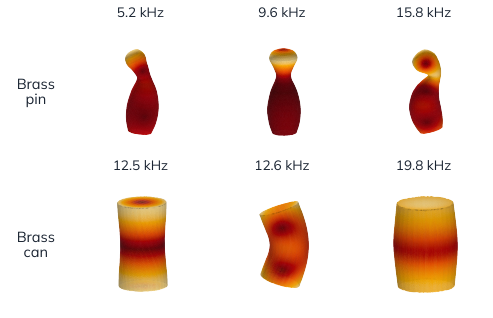}
\caption{\textbf{Vibration modes} of the brass pin and the brass can of the pair in \cref{fig:suppl_quadmask}, three modes each, with their frequencies. The color shows the size of the displacement, from dark to bright.}
\label{fig:suppl_modes}
\end{figure}

The primitive shapes include balls, blocks, dominoes, bottles, bowling pins, and cans, and their sizes vary from scene to scene. The everyday objects include crates, cardboard boxes, cases, totes, drums, pails, jerrycans, jugs, traffic cones, bowls, vases, busts, plates, trays, step stools, chairs, desks, shelves, small tables, kitchen utensils, and a power drill. They come from the props of NVIDIA SimReady~\cite{nvidia2026simready}, the ArchVis collection of Omniverse~\cite{nvidia2026omniverse}, and the YCB objects~\cite{calli2015ycb} among the Isaac Sim assets~\cite{nvidia2025isaacsim}. Each object has one acoustic material, such as ceramic, glass, wood, plastic, polycarbonate, iron, steel, brass, or cardboard. The density, Young's modulus, Poisson's ratio, $\alpha$, and $\beta$ of the first seven come from ObjectFolder~\cite{gao2021objectfolder,gao2022objectfolder}, and those of brass and cardboard from handbook values~\cite{cremer1988structure,rumble2018crc}. An everyday object keeps the material it is made of, such as brass for a brass vase and cardboard for a box, while the primitive shapes draw their materials at random.

For each object, isosurface stuffing~\cite{labelle2007isosurface} turns its watertight surface mesh into a tetrahedral mesh, and ARPACK~\cite{lehoucq1998arpack} solves for its vibration modes in Eq.~(1) of the main paper with the density, Young's modulus, and Poisson's ratio of its material, without the six rigid-body modes. Each mode decays with the damping ratio $\xi_i = (\alpha/\omega_i + \beta\,\omega_i)/2$ of the material. \cref{fig:suppl_modes} shows three modes of the brass pin and of the brass can of the pair in \cref{fig:suppl_quadmask}. The clear pins of this pair have the same shape as the brass pin, and their polycarbonate lowers the same three modes to 2.2, 3.9, and 6.5~kHz.

\subsection{Simulating a Pair}
\label{sec:suppl_sim_pair}

\begin{figure*}[t]
\centering
\includegraphics[width=\textwidth]{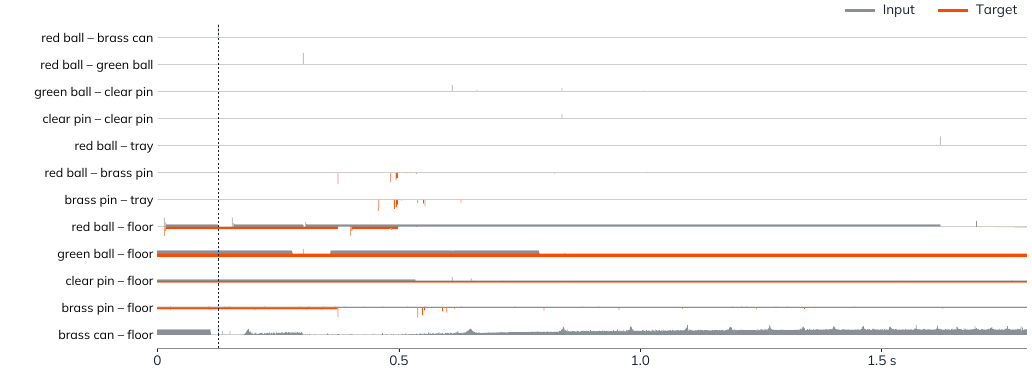}
\vspace{-6mm}
\caption{\textbf{Contact record} of the pair in \cref{fig:suppl_quadmask}. Each row is a pair of objects, and each line shows the impulse between them in one millisecond on a log scale, upward for the input clip and downward for the target clip. Resting contact forms a band and a collision a single tall line. The dashed line marks the first collision of the removed object.}
\label{fig:suppl_contacts}
\end{figure*}

We simulate the dynamics with PhysX in Isaac Sim, using its TGS solver at the time step of 0.1~ms. At every step, we record the pose and velocity of every object and every contact with its two objects, its position, and its impulse. The removed object first affects the other objects at its first collision in the input clip. Up to the last time step before this collision, the target clip copies the recorded poses of every remaining object from the input clip. From that step on, the simulation of the target clip continues from the recorded poses and velocities of the remaining objects, without the removed object. The remaining objects therefore move identically in the two clips until the removed object first affects them. \cref{fig:suppl_contacts} shows the contact record of the pair in \cref{fig:suppl_quadmask}. Until the red ball strikes the brass can, every remaining pair of objects has the same contacts in the two clips. Afterwards, the input clip has the collisions of the red ball with the green ball and the tray and of the green ball with the clear pins, and the target clip has the collisions of the red ball with the brass pin and of the brass pin with the tray.

\subsection{Rendering}
\label{sec:suppl_sim_render}

The RTX path tracer of Isaac Sim renders each frame of both clips from the poses recorded at its time. Both clips share the camera, the HDRI environment map, the floor, and the finishes of all objects, and the target clip never shows the removed object. The camera is a pinhole camera with a 16:9 sensor, and its distance to the scene is set so that the objects that take part in the interaction fit in the frame.

\subsection{Sound Synthesis}
\label{sec:suppl_sim_sound}

Each recorded contact impulse acts on an object at its surface vertex nearest to the contact point as a short force pulse, and the same impulse gives the rigid-body acceleration of the object for the acceleration noise. WaveBlender~\cite{xue2024waveblender} solves Eq.~(2) of the main paper for all objects in one domain, a box around the scene whose sides absorb the outgoing sound, and moves the objects to their recorded poses as the solve proceeds. The listener at the camera records the sound with its travel time from each object to the camera, at 144~kHz, and we resample it to 44.1~kHz. We scale the audio of both clips of a pair by the same gain, so their difference in loudness comes from the simulation.

\subsection{Removal Instructions}
\label{sec:suppl_sim_instr}

\begin{figure*}[t]
\centering
\begin{lrbox}{\promptbox}
\begin{minipage}{\dimexpr\textwidth-2\fboxsep-2\fboxrule\relax}
\sffamily\scriptsize\setlength{\parindent}{0pt}\setlength{\parskip}{0pt}%
{\bfseries System instruction}\par\smallskip
You annotate a paired physics-simulation dataset for an audio-video editing model. Each request shows the same scene twice: video 1 is BEFORE (the original simulation), video 2 is AFTER (identical except one object was removed before simulating, so that object, its motion, and its sounds are gone). A GROUND TRUTH block lists the objects and every audible impact with its exact time. The ground truth is authoritative: never contradict it and never invent objects, contacts, or times beyond it. Your value is grounded enrichment: appearance, motion, and sound wording that is verifiable in the pixels and audio.\par\medskip
{\bfseries Task}\par\smallskip
Watch both videos including audio, then write the removal instruction, an imperative editing instruction (as a reference, roughly thirty to seventy words) that turns BEFORE into AFTER by removing the object. It must be complete: the object's appearance, its motion, its impact sounds, and -- only where the ground truth shows them -- the knock-on changes to the remaining object's motion and audio. Rules: one flowing paragraph in plain, restrained wording; describe sounds in prose right next to what causes them; strictly no digits, timestamps, or durations anywhere -- order events with words such as `as', `then', `while'; do not invent camera motion; stay accurate for the entire clip, including after all motion has ended -- cover that ending naturally in your own words, never with a stock phrase.\par\medskip
{\bfseries GROUND TRUTH:}\par\smallskip
\{gt\}
\end{minipage}
\end{lrbox}
\fcolorbox{gray!45}{gray!6}{\usebox{\promptbox}}
\caption{\textbf{Prompt of Gemini for the removal instructions.}}
\label{fig:suppl_gemini_prompt}
\end{figure*}

For each simulated pair, Gemini~\cite{comanici2025gemini} (\texttt{gemini-\allowbreak 3.5-\allowbreak flash}) watches the input and target clips at 10 frames per second with their audio and reads a ground-truth block from the simulation records: every object with its material, size, and mass, and every audible impact of each clip with its time, its two objects, and their materials. With the prompt in \cref{fig:suppl_gemini_prompt}, it writes an imperative instruction that names the object to remove and describes its motion and impact sounds, followed by the resulting changes in the motion and sound of the remaining objects where the ground truth shows them. The instruction contains no numbers or times. For each method, we adapt the wording of this instruction to its prompting guidelines (\cref{sec:suppl_settings}).

\subsection{Checks}
\label{sec:suppl_sim_checks}

Every pair passes automatic checks before it enters the dataset. From the recorded contacts of each clip, we build the graph of its audible contacts and compare it with the contacts that the design requires in that clip. We also check that the remaining objects match in every frame of the two clips until the removed object first affects them, that every contact the design requires is audible in the rendered audio, and that the camera keeps the moving objects in view. Finally, we watch and listen to every validation and test pair.

\section{Quadmasks from the Simulation and from the VLM Agent}
\label{sec:suppl_masks}

\subsection{Quadmasks from the Simulation}
\label{sec:suppl_masks_sim}

\begin{figure*}[t]
\centering
\includegraphics[width=\textwidth]{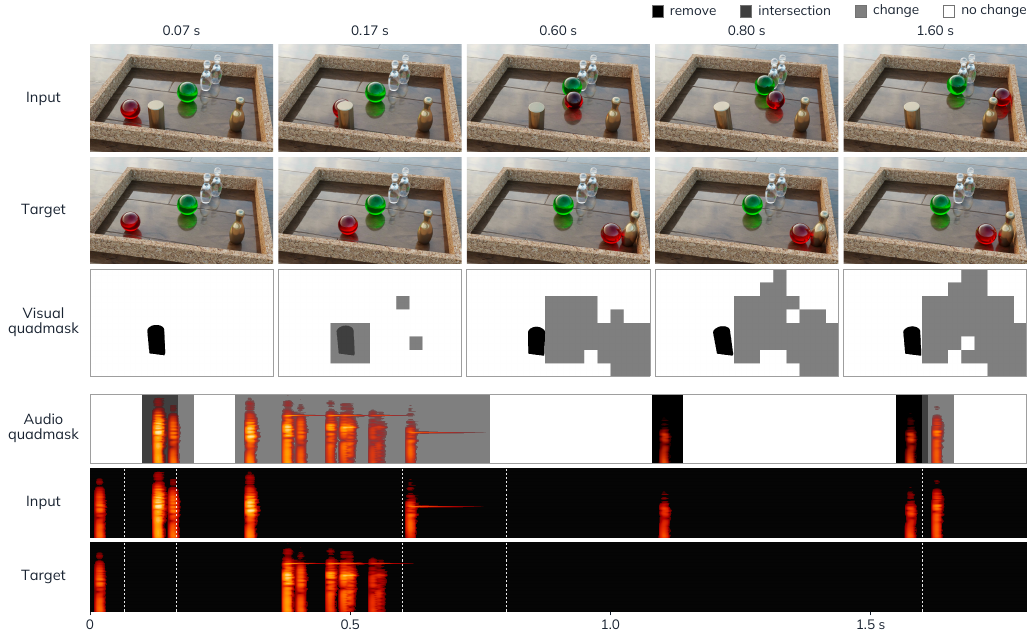}
\vspace{-6mm}
\caption{\textbf{Quadmasks from the simulation} for a pair from the IsaacWave test set. The brass can redirects the red glass ball into the green glass ball. Removing the can lets the ball roll straight into the brass pin. We show the input, the target, and the visual quadmask at five instants, then the audio quadmask with the sounds that differ between the two clips drawn over it, and the spectrograms of the input and target audio. The dashed lines mark the five instants.}
\label{fig:suppl_quadmask}
\end{figure*}

We compute the visual quadmask from renders, following VOID~\cite{motamed2026void}. Besides the input and target clips, we render the input clip a second time with the removed object hidden and every other object following its recorded poses, and we render the instance segmentation of the input clip. \emph{Remove} marks the pixels that the instance segmentation assigns to the removed object. \emph{Change} marks the pixels where the second render and the target clip differ. \emph{Intersection} marks pixels where both conditions apply, and \emph{no change} marks those where neither applies. As VOID does, we then extend \emph{change} to every cell of a coarse grid that contains a changed pixel, while \emph{remove} and \emph{intersection} keep the outline of the removed object.

For the audio quadmask, we compute how loud each object sounds in each audio frame and frequency band from its recorded contacts, with its vibration modes and acceleration noise as in the simulation, and we scale these sounds to the rendered audio of the two clips. From these sounds, \emph{remove} marks sounds from contacts involving the removed object, and \emph{change} marks frames where the contact sounds of the remaining objects differ between the two clips. \emph{Intersection} marks audio frames where both conditions apply, and \emph{no change} marks those where neither applies. \cref{fig:suppl_quadmask} shows the visual and audio quadmasks of a test pair.

\subsection{Quadmasks from the VLM Agent}
\label{sec:suppl_masks_agent}

\begin{figure}[t]
\centering
\includegraphics[width=\columnwidth]{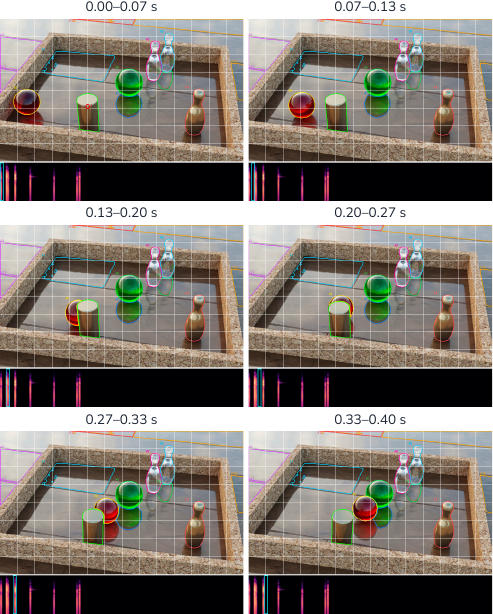}
\caption{\textbf{Part of a sheet that the VLM agent reads}, for the pair in \cref{fig:suppl_quadmask}. Each tile shows a frame of the input with the grid and the outlines of the objects, green for the target object. Below the frame is the spectrogram of the whole input audio, and a cyan box marks the time given above the tile. The first frame also shows the click. The red ball hits the can at 0.13~s and the green ball at 0.30~s.}
\label{fig:suppl_sheet}
\end{figure}

\begin{figure*}[t]
\centering
\begin{lrbox}{\promptbox}
\begin{minipage}{\dimexpr\textwidth-2\fboxsep-2\fboxrule\relax}
\sffamily\scriptsize\setlength{\parindent}{0pt}\setlength{\parskip}{0pt}%
{\bfseries How to decide}\par\smallskip
\textbf{1. Write the ledger of the description for yourself:} (a) the object to remove; (b) every object the description says behaves differently and how (stays put, moves elsewhere, stops earlier, is no longer hit, is newly hit, falls or does not fall); (c) the input's events that vanish; (d) the counterfactual's events in order, each with the thing struck and what it does; (e) the end state. Everything it does not mention behaves the same: do not list it.\par\smallskip
\textbf{2. Choose what to erase: the clicked object, whole, and nothing else.} Name what each click lands on and follow its outline in the zoomed click, the first frame with and without the outlines, both rows of the candidate outlines and the sheets. What is fixed to it belongs to it; a separate body it leans on, stands on or carries is not, unless the first sentence names them as one object (a tower, a stack or a rail of several pieces named as one thing is one object). The right letter covers the object with every piece, on the click frame and later, and takes in nothing else; a candidate can lose a fast or falling object or spread onto a body that touches it, so prefer the letter that still fits on the later frame. A piece your letters miss is added only when its tracked number holds nothing but that piece. Never erase the mover, the floor, the table, a ramp or anything the description names as present in the counterfactual.\par\smallskip
\textbf{3. Divergence frame.} The first frame a moving body touches the removed object in the input, or the frame a body the removed object supports or pushes first moves. Find the last sheet frame before the touch and the first with it, then look at the single frames between them; the frames in which each track touches the removed object and the frame-accurate events of the tracks help when the default outline fits. If in doubt take one frame earlier, never later. If the removed object touches nothing and nothing touches it, there is no divergence frame and no object to list.\par\smallskip
\textbf{4. Measure the input before you estimate anything.} For each moving body in the ledger take its position at the last frame before the divergence and its velocity (px per frame) over the last 5 to 8 frames of free motion, from the tracks, the sheets or your own measurement on the frames; read radii and footprints from the boxes; where something falls in the input, measure its fall (px per frame$^2$) and use it for the counterfactual's falls. Use measured numbers, not typical ones.\par\smallskip
\textbf{5. Build each path, one stage at a time.} These are rigid-body simulations: a body moves straight on at nearly constant speed (a rolling ball slows only a little) until it touches something; a falling body accelerates as measured; what the removed object supported falls at once. A struck body moves away along the line through the contact point and the centres; the striking body keeps going with less speed after hitting a light body (a pin, a domino, a small block), and comes back or stops after hitting a heavy or fixed one (a wall, a rail, a large block). A body no longer deflected or stopped by the removed object continues its measured motion until it hits what the description says, then does what it says. Contact happens when the outlines meet along the path. Keyframes at least every 5 frames while a body moves and at every contact, until it rests where the description says; continue to the last frame or until it leaves the frame.\par\smallskip
\textbf{6. Count the impacts of your plan.} List every moment something strikes something on your paths, with its frame: the mover's hits, each landing and bounce, each toppled piece landing, each domino or pin hitting the next. Each must be visible on a path at that frame (a kink, a change of speed, the end of a fall, or the first frame of an object's entry). Check the description's every collision has its frame and that nothing collides on your paths that the description excludes.\par\smallskip
\textbf{7. List the other objects, sparingly:} set in motion in the input only because of the removed object: at rest from the frame it first moves (when it travels at least 6 px in the input); set in motion only in the counterfactual, or moving differently: a path from the frame it is first touched; toppling: a path for its centre over its fall (a domino or pin falls in about 6 to 12 frames; measure one in the input if any falls there). Never the floor, a ramp or anything the ledger does not name, and never the removed object (the erased region takes care of it).
\end{minipage}
\end{lrbox}
\fcolorbox{gray!45}{gray!6}{\usebox{\promptbox}}
\caption{\textbf{Steps that the VLM agent follows} to predict the quadmasks.}
\label{fig:suppl_agent_steps}
\end{figure*}

As in the VLM-guided quadmasks of VOID, the quadmasks in the agentic-mask setting come from the VLM agent~\cite{anthropic2025claudecode}, which sees the input audio and video, the removal instruction, and the click on the target object. From the click, SAM~2.1~\cite{ravi2025sam2} proposes nested outlines of the target object, from a part of it to a group around it, and tracks each through the clip, forward and backward from the clicked frame. It also outlines the other objects and tracks those that move. The agent reads the removal instruction, the click, and these outlines and tracks. For each tracked object, it also reads the frames in which the object moves, its position every five frames, and the frames at which it starts, stops, turns, speeds up, or slows down, with the nearest object at that frame. Its main view of the clip is a set of sheets that show the input from its first frame to its last at full size, with the outlines and the grid (\cref{fig:suppl_sheet}). Below each frame is the spectrogram of the whole input audio, with a box at the time of that frame, so each sound can be matched to the frame in which it happens. Following the steps in \cref{fig:suppl_agent_steps}, the agent then predicts which outline covers the target object, the frame at which the removed object first affects the other objects, the path that each affected object takes without the removed object, and the time spans of the sounds from contacts involving the removed object and of the contact sounds of the remaining objects that differ between the two clips. An affected object that moves in the input only because of the removed object stays at rest instead. In the visual quadmask, \emph{remove} marks that outline on every frame. From the frame at which the removed object first affects the other objects, \emph{change} marks every grid cell that an affected object covers in the input but not on its path, or the reverse. In the audio quadmask, \emph{remove} marks the spans of the sounds from contacts involving the removed object, and \emph{change} marks the other spans. \emph{Intersection} and \emph{no change} are defined as in the simulated quadmasks. Finally, the quadmasks are drawn on the same sheets, with the removed region and the change cells tinted, and the audio spans are drawn on the spectrogram of the input audio. The agent checks them once and corrects their errors.

The agent runs on every clip in the same fixed environment. Each session of the agent uses Claude Opus 5.5 (\texttt{claude-opus-5-5}) at effort level \texttt{xhigh} inside its own container, built from one Docker image. The image fixes the versions of Claude Code (2.1.319), of Python and its libraries, and of ffmpeg, so on every clip the agent has the same tools to measure positions and times in the frames and the audio. The container holds only a copy of the clip's input and the files described above, and its only network access is to the model's API.

\section{Training Details}
\label{sec:suppl_train}

\begin{table}[t]
\centering
\footnotesize
\setlength{\tabcolsep}{4.5pt}
\begin{tabular}{@{}l*{5}{c}l@{}}
\toprule
& \multicolumn{3}{c}{LoRA} & \multicolumn{2}{c}{Mask branch} & \\
\cmidrule(lr){2-4} \cmidrule(lr){5-6}
& Video & Audio & Cross & Video & Audio & Loss \\
\midrule
Baseline & \ding{51} & \ding{51} & \ding{51} & & & Video + audio \\
Stage 1 & \ding{51} & & & \ding{51} & & Video \\
Stage 2 & & \ding{51} & & & \ding{51} & Audio \\
Stage 3 & \ding{51} & \ding{51} & \ding{51} & \ding{51} & \ding{51} & Video + audio \\
\bottomrule
\end{tabular}
\caption{\textbf{Weights trained in each stage}, and the loss of each stage. The LoRA weights are those of the video stream, of the audio stream, and of the cross-attention between the streams.}
\label{tab:suppl_stages}
\end{table}

The frozen VAEs of LTX-2.5 encode the input and target video at $768 \times 448$ pixels and 30 frames per second, and the input and target audio as log-mel spectrograms with one frame every 10~ms. The reference tokens of the input are free of noise and share the self-attention of their stream with the target tokens. The flow-matching loss of each stream is computed on its target tokens alone.

During training, both quadmasks come from the simulation records of each pair (\cref{sec:suppl_masks}). The visual quadmask, a video with one grey level per label (\cref{fig:suppl_quadmask}), is encoded by the frozen video VAE. The audio quadmask becomes a spectrogram for the frozen audio VAE, in which each 10-ms frame takes one fixed level per label across all mel bands. The resulting mask tokens are aligned with the tokens of their stream and enter only its mask branch. When a mask is dropped for a training sample, its branch receives mask tokens of zero, and the two masks are dropped independently of each other.

\cref{tab:suppl_stages} lists the weights that each stage trains and the loss it uses. Each stage starts from the weights of the previous stage, and each mask branch starts as a copy of the first four blocks of LTX-2.5, with its output projections initialized to zero. The baseline in Tab.~4 of the main paper has no mask branch and trains the LoRA weights of both streams and of the cross-attention between them on the sum of the two losses.

\section{Settings of All Methods}
\label{sec:suppl_settings}

We run each method with its released code, weights, and settings, and adapt only its inputs and the format of its outputs to our clips. The removal instruction reaches each method in the form that its prompting guidelines ask for, as described below. In the simulated-mask setting, the quadmasks come from the simulation records, and in the agentic-mask setting, from the VLM agent (\cref{sec:suppl_masks}). Within each setting, the methods that take masks receive the same quadmasks, and each uses the labels that it takes as input. Each method generates at its own resolution and frame rate. For the metrics, we take, for each frame of the clip at 30 frames per second, the output frame nearest in time, resize it to $768 \times 448$ pixels, and cut the output audio to the length of the clip.

\begin{table*}[t]
\centering
\footnotesize
\setlength{\tabcolsep}{4.8pt}
\renewcommand{\arraystretch}{1.0}
\settowidth{\tabmethodw}{LTX-2.5 IC-LoRA + SAM Audio}%
\settoheight{\tablabelw}{\scriptsize Released}%
\begin{tabular}{@{}p{\tablabelw}p{\tabmethodw} *{9}{c}}
\toprule
& & \multicolumn{4}{c}{\textbf{Video}} & \multicolumn{4}{c}{\textbf{Audio}} & {\textbf{Sync}} \\
\cmidrule(lr){3-6} \cmidrule(lr){7-10} \cmidrule(l){11-11}
& Method & {PSNR$\uparrow$} & {DreamSim$\downarrow$} & {DINOv2$\uparrow$} & {LPIPS$\downarrow$} & {LSD$\downarrow$} & {CPRS$\uparrow$} & {KL PaSST$\downarrow$} & {KL PANNs$\downarrow$} & {DeSync$\downarrow$} \\
\midrule
 & \textcolor{gray}{Unedited input} & \textcolor{gray}{23.73} & \textcolor{gray}{0.162} & \textcolor{gray}{0.744} & \textcolor{gray}{0.118} & \textcolor{gray}{1.26} & \textcolor{gray}{0.253} & \textcolor{gray}{0.71} & \textcolor{gray}{1.54} & \textcolor{gray}{0.04} \\
\midrule
 & VOID + MMAudio & 27.64 & 0.056 & 0.906 & 0.159 & 1.70 & 0.533 & 2.65 & 2.17 & 0.17 \\
 & VOID + HunyuanVideo-Foley & 27.64 & 0.056 & 0.906 & 0.159 & 2.02 & \uuline{0.558} & 3.02 & 4.12 & 0.16 \\
 & Object-WIPER + MMAudio & 23.95 & 0.165 & 0.723 & 0.227 & 2.27 & 0.507 & 2.89 & 3.41 & 0.19 \\
 & LTX-2.5 IC-LoRA + SAM Audio & 22.45 & 0.173 & 0.666 & 0.236 & \uuline{1.36} & 0.426 & 1.27 & 1.70 & 0.31 \\
 & AVED & 21.36 & 0.207 & 0.717 & 0.252 & 1.44 & 0.390 & \uuline{0.71} & \textbf{1.47} & \textbf{0.12} \\
 & InstructAV2AV & 24.14 & 0.143 & 0.783 & 0.212 & 1.45 & 0.418 & 1.80 & 2.43 & 0.27 \\
 & MiniMax H3 & 18.79 & 0.110 & 0.871 & 0.299 & \textbf{1.32} & 0.324 & 0.96 & 1.73 & \uuline{0.15} \\
\multirow{-8}{*}{\rotatebox[origin=c]{90}{\scriptsize Released}} & Gemini Omni Flash & 23.00 & \uuline{0.051} & \uuline{0.914} & \uuline{0.154} & 1.37 & 0.354 & \textbf{0.66} & \uuline{1.53} & 0.17 \\
\midrule
 & VOID + MMAudio & \uuline{27.93} & 0.063 & 0.887 & 0.164 & 1.71 & 0.510 & 2.35 & 2.31 & \uuline{0.15} \\
 & VOID + HunyuanVideo-Foley & \uuline{27.93} & 0.063 & 0.887 & 0.164 & 2.09 & 0.554 & 2.99 & 3.86 & 0.19 \\
 & InstructAV2AV & 23.43 & 0.134 & 0.811 & 0.158 & 2.59 & 0.502 & 2.32 & 2.58 & 0.42 \\
\rowcolor{oursrow}\cellcolor{white}\multirow{-4}{*}{\rotatebox[origin=c]{90}{\scriptsize Trained}} & \textbf{GRAVITY (ours)} & \textbf{27.94} & \textbf{0.044} & \textbf{0.920} & \textbf{0.089} & 1.48 & \textbf{0.607} & 1.48 & 1.59 & \textbf{0.12} \\
\bottomrule
\end{tabular}
\caption{\textbf{Comparison on the real-world recordings with the second recording as a pseudo reference} (52 pairs, agentic masks). The second recording is a separate take of the scene set up again without the object. In the frames that the removal does not change, it differs from the first recording by an LSD of 0.92, compared with 0.07 between the two simulations of a pair. The unedited input is shown for reference.}
\label{tab:real_pseudo}
\end{table*}

\begin{table*}[t]
\centering
\begin{minipage}[c]{0.40\textwidth}
\centering
\footnotesize
\setlength{\tabcolsep}{6pt}
\begin{tabular}{@{}lccc@{}}
\toprule
 & \multicolumn{2}{c}{Audio} & \\
\cmidrule(lr){2-3}
Judge & Removal & Consequence & Overall \\
\midrule
LSD & 69.0 & 67.8 & 67.8 \\
CPRS & 77.6 & 78.0 & 74.6 \\
KL PaSST & 56.9 & 55.9 & 59.3 \\
KL PANNs & 60.3 & 61.0 & 62.7 \\
\midrule
VLM agent & \textbf{96.6} & \textbf{96.6} & \textbf{94.1} \\
\bottomrule
\end{tabular}
\end{minipage}\hfill
\begin{minipage}[c]{0.56\textwidth}
\caption{\textbf{Agreement with the majority of participants} on the comparisons of the human study, in percent. The metrics are computed against the second recording, and comparisons with a tied vote are left out.}
\label{tab:agree}
\end{minipage}
\end{table*}

\begin{table*}[t]
\centering
\footnotesize
\setlength{\tabcolsep}{5pt}
\begin{tabular}{@{}l*{5}{c}@{}}
\toprule
& \multicolumn{2}{c}{\textbf{Video}} & \multicolumn{2}{c}{\textbf{Audio}} & {\textbf{Audio-Visual}} \\
\cmidrule(lr){2-3} \cmidrule(lr){4-5} \cmidrule(l){6-6}
GRAVITY vs. & Rem. & Cons. & Rem. & Cons. & Overall \\
\midrule
Gemini Omni Flash & 89.2 [77.5, 97.5] & 90.8 [77.5, 99.2] & 95.0 [86.7, 100.0] & 94.2 [85.0, 100.0] & 95.8 [87.5, 100.0] \\
MiniMax H3 & 80.0 [63.3, 92.5] & 79.2 [60.0, 94.2] & 89.2 [75.8, 98.3] & 89.2 [75.8, 98.3] & 87.5 [71.7, 99.2] \\
InstructAV2AV$^\dagger$ & 87.5 [71.7, 98.3] & 87.5 [73.3, 97.5] & 93.3 [82.5, 100.0] & 92.5 [80.0, 100.0] & 90.8 [77.5, 99.2] \\
VOID$^\dagger$ + MMAudio & 97.5 [91.7, 100.0] & 97.5 [90.0, 100.0] & 99.2 [95.0, 100.0] & 99.2 [95.0, 100.0] & 99.2 [95.0, 100.0] \\
\textbf{All methods} & \textbf{88.5} [80.6, 94.8] & \textbf{88.8} [80.0, 95.6] & \textbf{94.2} [88.3, 98.1] & \textbf{93.8} [87.3, 98.3] & \textbf{93.3} [86.0, 98.3] \\
\bottomrule
\end{tabular}
\caption{\textbf{Preference for GRAVITY in the human study, with 95\% intervals}, in percent of answers. The values are those of Tab.~5 of the main paper. $^\dagger$Fine-tuned on IsaacWave.}
\label{tab:suppl_human_ci}
\end{table*}

\vspace{1mm}
\noindent\textbf{GRAVITY} receives the input video and audio, the removal instruction, and both quadmasks, and generates the target video and audio at $768 \times 448$ pixels and 30 frames per second.

\vspace{1mm}
\noindent\textbf{Cascades with video-to-audio models.} VOID~\cite{motamed2026void} runs its two released passes on the input video with the visual quadmask. MMAudio~\cite{cheng2025mmaudio} (\texttt{large\_44k\_v2}) or HunyuanVideo-Foley~\cite{shan2025hunyuanvideo} (XXL) then generates the audio of the edited video from a short description of the sounds of the edited clip, written from the removal instruction. Object-WIPER~\cite{kushwaha2026object}, run through the implementation that its authors link, removes from the input video the region of the target object that the remove and intersection labels of the visual quadmask give. It takes a source prompt that describes the input video and a target prompt that describes the edited video, both written from the removal instruction, and MMAudio then generates the audio of its edited video.

\vspace{1mm}
\noindent\textbf{Cascade with SAM Audio.} The In-Outpainting IC-LoRA~\cite{huang2024context} of LTX-2.5~\cite{hacohen2026ltx} regenerates the region of the target object, painted green in the input video as in Lightricks' inpainting workflow. SAM Audio~\cite{shi2025sam} (large) then removes the sound of the target object from the input audio. It receives the text ``sound of'' followed by the name of the target object in the removal instruction and, as time spans, the frames that the audio quadmask labels remove or intersection.

\vspace{1mm}
\noindent\textbf{Audio-visual editing models.} AVED~\cite{Lin2025WACV} edits the input video and audio together. It takes a source prompt that describes the input clip and its sounds and a target prompt that describes the edited clip and its sounds, both written from the removal instruction. InstructAV2AV~\cite{zheng2026instructav2av} edits the input video and audio from the removal instruction, with its released weights for removal.

\vspace{1mm}
\noindent\textbf{Audio-video generators.} MiniMax H3~\cite{minimax2026h3} (H3-Base-Ref2VA) generates the edited clip and its audio with the input video and audio as its reference and a prompt in the format of MiniMax's prompting guide, written from the removal instruction. Gemini Omni Flash~\cite{kavukcuoglu2026geminiomni} (\texttt{gemini-omni-1.1-flash-preview}) receives the input clip and the removal instruction through its API, with the task set to editing, and returns the edited clip with the audio that it generates.

\vspace{1mm}
\noindent\textbf{Fine-tuned methods.} We fine-tune VOID on the IsaacWave training split and give it the same visual quadmask as GRAVITY. We fine-tune InstructAV2AV from its released weights for removal on the same split, with the removal instruction as input.

\section{Real-World Recordings with a Pseudo Reference}
\label{sec:suppl_real}

\begin{figure*}[t]
\centering
\begin{lrbox}{\promptbox}
\begin{minipage}{\dimexpr\textwidth-2\fboxsep-2\fboxrule\relax}
\sffamily\scriptsize\setlength{\parindent}{0pt}\setlength{\parskip}{0pt}%
\begin{minipage}[t]{0.485\linewidth}
{\bfseries Task: compare two results of an object-removal edit}\par\smallskip
A short real recording with sound, the \textbf{input}, was given to two systems together with an instruction that names one object to remove. Each system returned an edited video with sound: result \textbf{A} and result \textbf{B}. You compare the two and answer five questions, each with A or B. The questions ask which result better removes the object and better shows what would happen without it, in the picture and in the sound.\par\medskip
{\bfseries Your files}
\promptitem{\textbullet}The instruction both systems received.
\promptitem{\textbullet}Sheets: the four clips side by side through time. Every row is one moment (every second frame); the four columns are the input, the reference, A and B, each frame whole, at half size. Under every frame is that clip's own sound as a spectrogram of the whole clip (time from left to right, 50~Hz at the bottom to 20~kHz at the top, bright is loud), with a cyan box at the row's moment.
\promptitem{\textbullet}The four spectrograms large, one under the other, on one time axis and one colour scale.
\promptitem{\textbullet}The four clips as video with sound, their sound alone, and every frame at full size.
\par\smallskip
The \textbf{reference} is a second real recording of the same scene, set up again without the object: a reference for the outcome (a pseudo ground truth).\par\smallskip
You have Bash with Python~3 (numpy, scipy, Pillow, imageio with PyAV, soundfile, OpenCV, matplotlib) and ffmpeg. There is no internet. You cannot hear: read the sound from the spectrograms and from the audio files with your own code.
\end{minipage}\hfill
\begin{minipage}[t]{0.485\linewidth}
{\bfseries How to work}\par\smallskip
\textbf{1. Open every sheet first.} Open every sheet, from the first to the last, and then the large spectrograms, before you judge anything: together they are your view of the four clips, picture and sound.\par\smallskip
\textbf{2. The input and the reference.} Which object does the instruction name, and what part does it have in the input: what touches it, and which sounds come from it or from what it causes? What happens in the reference, and what does it sound like?\par\smallskip
\textbf{3. A and B, each on its own.} For each result, in the picture: what became of the object, on every frame; what the other things do, and when. In the sound: which sounds are there, and when. An impact shows in a spectrogram as a sharp vertical stripe that starts at once over a wide band; ringing metal, glass or ceramic leaves horizontal lines behind it.\par\smallskip
\textbf{4. Look closer wherever a detail decides.} The sheets show the frames at half size and every second frame: open frames at full size, and measure with your own code whatever helps (differences between frames, positions, the times and levels of sounds in the audio files).\par\smallskip
\textbf{5. Answer.} Give each question its own answer from what you observed; the answers need not agree with each other.\par\medskip
{\bfseries The five questions}
\promptitem{1.}\texttt{visual\_removal}: Which video better removes the object?
\promptitem{2.}\texttt{visual\_consequence}: Which video better shows what would happen without the object?
\promptitem{3.}\texttt{audio\_removal}: Which audio better removes the object's sound?
\promptitem{4.}\texttt{audio\_consequence}: Which audio better matches what would happen without the object?
\promptitem{5.}\texttt{overall}: Overall, which result better shows what would happen without the object?
\par\smallskip
Every answer is exactly ``A'' or ``B''. There is no tie and no ``neither'': when the two are close, or both are poor, choose the one that is better on balance.
\end{minipage}
\par\medskip
{\bfseries What you write}\par\smallskip
Your answers, written only after you have opened every sheet and the large spectrograms:
\begin{verbatim}
{
  "input": "the object and its part in the input, picture and sound, with frames and times",
  "reference": "what happens in the reference, picture and sound, with frames and times",
  "A": {"video": "what you observed in A's picture", "audio": "what you observed in A's sound"},
  "B": {"video": "what you observed in B's picture", "audio": "what you observed in B's sound"},
  "answers": {"visual_removal": "A or B", "visual_consequence": "A or B", "audio_removal": "A or B",
              "audio_consequence": "A or B", "overall": "A or B"},
  "reasons": {"visual_removal": "one or two sentences", "visual_consequence": "one or two sentences",
              "audio_removal": "one or two sentences", "audio_consequence": "one or two sentences",
              "overall": "one or two sentences"}
}
\end{verbatim}
\end{minipage}
\end{lrbox}
\fcolorbox{gray!45}{gray!6}{\usebox{\promptbox}}
\caption{\textbf{Prompt of the VLM judge} in the agent evaluation. Results A and B are the outputs of GRAVITY and a baseline, and each comparison is judged twice, once in each order.}
\label{fig:suppl_judge_prompt}
\end{figure*}

\noindent To compare the metrics of \cref{tab:real_pseudo} with human judgment, we take the 60 comparisons of the human study (Tab.~5 of the main paper). For each comparison, a metric prefers the output with the better score against the second recording, and we count how often this preference matches the majority of the participants. \cref{tab:agree} reports this agreement next to that of the VLM agent.

\section{Human Study}
\label{sec:suppl_human}

\begin{table}[t]
\centering
\footnotesize
\setlength{\tabcolsep}{5pt}
\begin{tabular}{@{}l*{5}{c}@{}}
\toprule
& \multicolumn{2}{c}{\textbf{Video}} & \multicolumn{2}{c}{\textbf{Audio}} & {\textbf{Audio-Visual}} \\
\cmidrule(lr){2-3} \cmidrule(lr){4-5} \cmidrule(l){6-6}
Participant & Rem. & Cons. & Rem. & Cons. & Overall \\
\midrule
P1 & 55 & 57 & 60 & 60 & 60 \\
P2 & 52 & 51 & 57 & 57 & 55 \\
P3 & 57 & 53 & 56 & 54 & 58 \\
P4 & 51 & 51 & 52 & 51 & 51 \\
P5 & 57 & 60 & 59 & 60 & 60 \\
P6 & 57 & 57 & 59 & 59 & 59 \\
P7 & 46 & 46 & 52 & 52 & 49 \\
P8 & 50 & 51 & 57 & 57 & 56 \\
\bottomrule
\end{tabular}
\caption{\textbf{Preference for GRAVITY by participant}: the number of the 60 comparisons in which each participant preferred GRAVITY, for each question.}
\label{tab:suppl_human_pp}
\end{table}

\begin{figure*}[t]
\centering
\includegraphics[width=\textwidth]{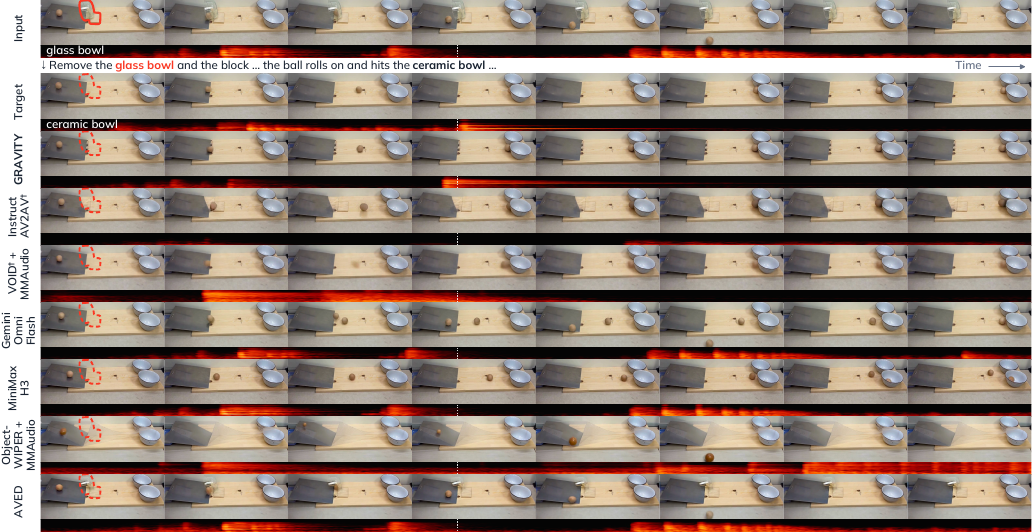}
\caption{\textbf{Removing the glass bowl and the block from a real recording.} Without them, the ball rolls on and hits the ceramic bowl. The white dashed line marks this contact in the target recording. GRAVITY generates this contact and its ceramic ring close to the line. Gemini Omni Flash splits the ball in two and keeps the sound of the input, including the hit on the glass bowl. InstructAV2AV$^\dagger$ and VOID$^\dagger$ + MMAudio produce no hit at the ceramic bowl. $^\dagger$Fine-tuned on IsaacWave.}
\label{fig:case_glass}
\end{figure*}

\cref{tab:suppl_human_ci} gives the 95\% interval of each entry of the human study in Tab.~5 of the main paper. As in the main paper, the intervals come from bootstrapping over participants and pairs, with 10,000 resamples. \cref{tab:suppl_human_pp} gives, for each of the eight participants, the number of the 60 comparisons in which they preferred GRAVITY for each question. Each participant saw the 60 comparisons in an order of their own, with GRAVITY shown as result A in 30 of them, and chose one of the two results for each question.

{\interlinepenalty=10000 The agent evaluation asks the VLM judge the same five questions as the human study, with the prompt in \cref{fig:suppl_judge_prompt}.\par}

\renewcommand{\dblfloatpagefraction}{0.85}

\section{More Case Studies}
\label{sec:suppl_case}

\begin{figure*}[p]
\centering
\includegraphics[width=\textwidth]{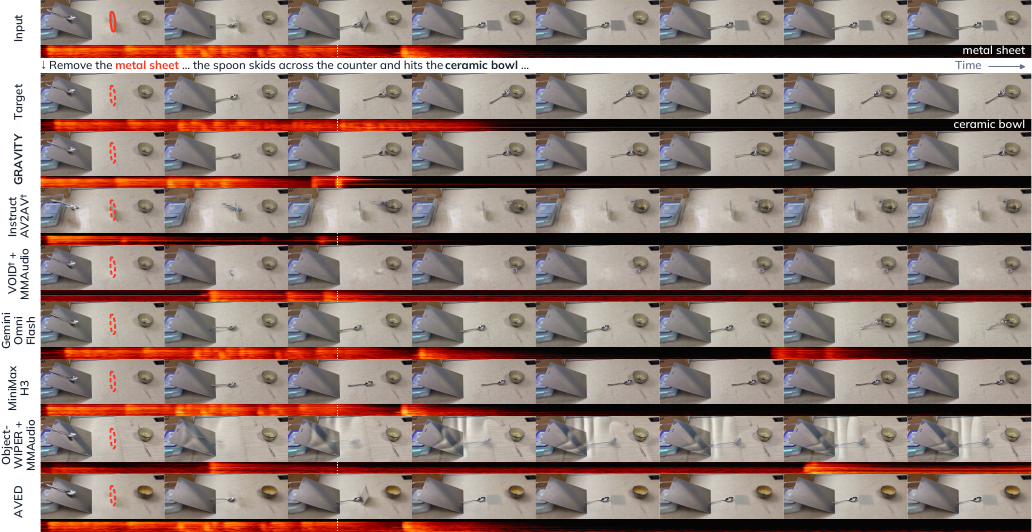}
\caption{\textbf{Removing the upright metal sheet from a real recording.} Without the sheet, the spoon skids across the counter and hits the ceramic bowl. The white dashed line marks this contact in the target recording. GRAVITY generates this contact and its sound close to the line. With Gemini Omni Flash, the spoon still hits an invisible wall where the sheet was and keeps the original sounds. It then suddenly flies onto the bowl. MiniMax H3 removes the sheet but keeps the sound of its fall, and its spoon never hits the bowl. $^\dagger$Fine-tuned on IsaacWave.}
\label{fig:case_spoon}
\end{figure*}

\begin{figure*}[p]
\centering
\includegraphics[width=\textwidth]{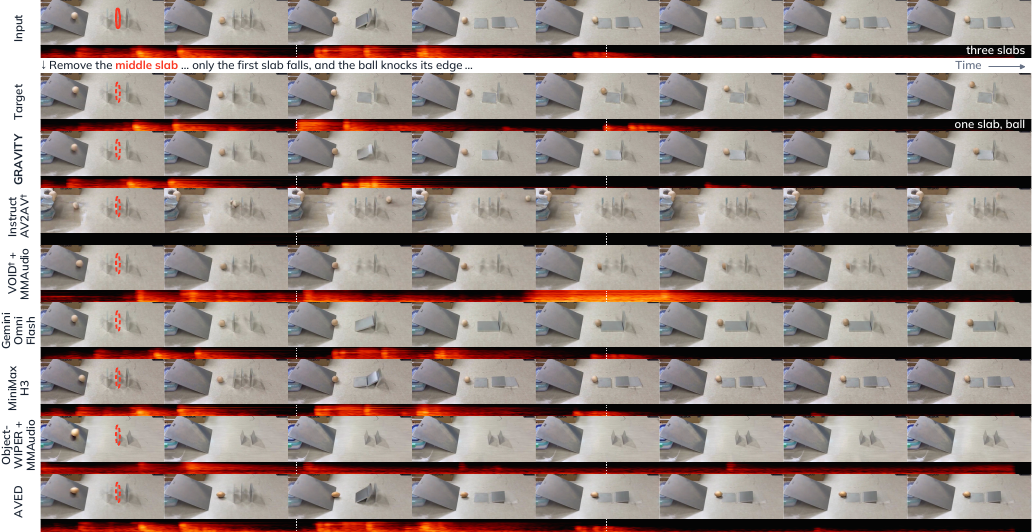}
\caption{\textbf{Removing the middle slab from a real recording.} Without the middle slab, only the first slab falls, the last one stays standing, and the ball later knocks the edge of the fallen slab. The white dashed lines mark the landing of the slab and this knock in the target recording. GRAVITY lets only the first slab fall and generates the sound of its landing. Gemini Omni Flash removes the middle slab, but the first slab stretches from a square into a long rectangle as it falls and hits the last slab, and the three impacts of the input remain. MiniMax H3 keeps the middle slab, and all three slabs fall. $^\dagger$Fine-tuned on IsaacWave.}
\label{fig:case_slabs}
\end{figure*}

\begin{figure*}[p]
\centering
\includegraphics[width=\textwidth]{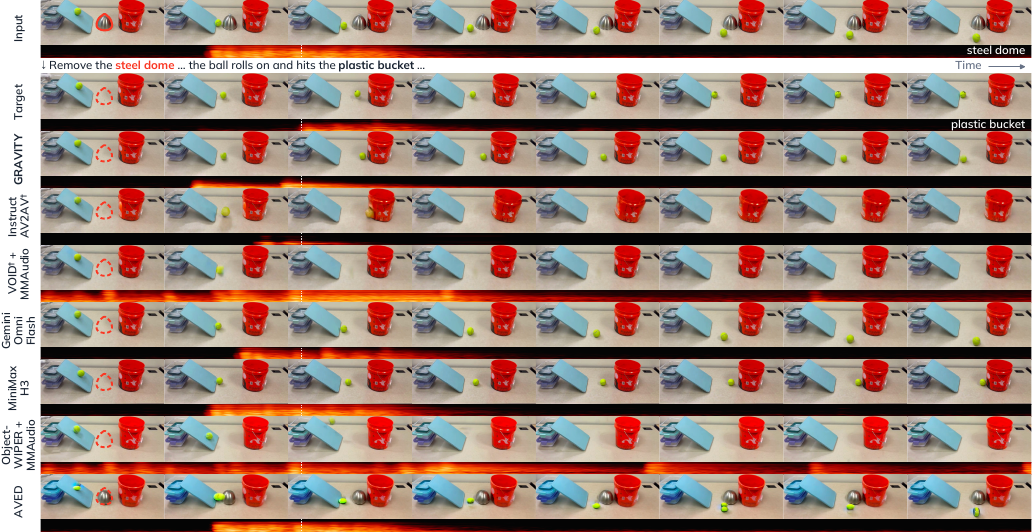}
\caption{\textbf{Removing the steel dome from a real recording.} Without the dome, the ball rolls on, hits the plastic bucket, and bounces back. The white dashed line marks this contact in the target recording. GRAVITY generates this contact and its sound close to the line, and the ball also bounces back. With Gemini Omni Flash and MiniMax H3, the ball still hits an invisible wall where the dome was and keeps the original impact sound. $^\dagger$Fine-tuned on IsaacWave.}
\label{fig:case_dome}
\end{figure*}

\begin{figure*}[p]
\centering
\includegraphics[width=\textwidth]{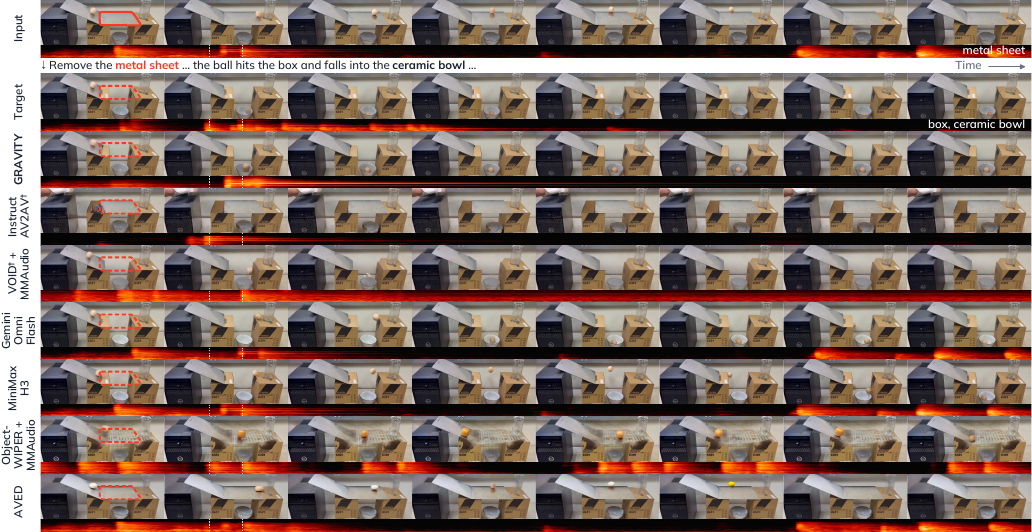}
\caption{\textbf{Removing the metal sheet that lies across two boxes from a real recording.} Without the sheet, the ball flies off the ramp, hits the box, and falls into the ceramic bowl. The white dashed lines mark these two contacts in the target recording. GRAVITY drops the ball into the bowl, with its sound close to the lines. With Gemini Omni Flash and MiniMax H3, the ball rolls across the air gap where the sheet was and keeps its original sounds. $^\dagger$Fine-tuned on IsaacWave.}
\label{fig:case_sheet}
\end{figure*}

\cref{fig:case_glass,fig:case_spoon,fig:case_slabs,fig:case_dome,fig:case_sheet} show more removals from IsaacWave-Real.

\DblFloatBarrier

\end{document}